\documentclass[letterpaper]{article} 
\usepackage[ccby]{aaai2027}  
\usepackage[hyphens]{url}  
\usepackage{graphicx} 
\usepackage{natbib}  
\usepackage{caption} 
\usepackage{booktabs}
\usepackage{amsmath, amssymb}
\usepackage{enumitem}
\graphicspath{{Figures/}}  
\newcommand{\gnorm}{\texttt{scene\_norm}}
\newcommand{\chl}{CHL}

\title{BloomField: Benchmarking Whole-Lake Chlorophyll-\textit{a} Field Reconstruction
from Trusted Stations and Biased Satellites}

\author{
  Ke Yu\textsuperscript{\rm 1,2,3,4},
  Yu Shen\textsuperscript{\rm 1,2,3},
  Yuwei Huang\textsuperscript{\rm 1,2,3},
  Ziyue Li\textsuperscript{\rm 4},
  Huan Zhang\textsuperscript{\rm 1,2,3}\corresponding,
  Shen Qu\textsuperscript{\rm 1,2,3,5}\corresponding
}
\affiliations{
  \textsuperscript{\rm 1}Center for Energy and Environmental Policy Research, Beijing Institute of Technology, Beijing 100081, China\\
  \textsuperscript{\rm 2}School of Management, Beijing Institute of Technology, Beijing 100081, China\\
  \textsuperscript{\rm 3}Beijing Lab for System Engineering of Carbon Neutrality, Beijing 100081, China\\
  \textsuperscript{\rm 4}Heilbronn Data Science Center, Technical University of Munich, 74076 Heilbronn, Germany\\
  \textsuperscript{\rm 5}Faculty of Resources and Mining, Xinjiang University of Technology, Hotan, Xinjiang 848000, China\\
  zhanghuan19@bit.edu.cn, squ@bit.edu.cn
}

\begin{document}

\maketitle

\begin{abstract}
Algal blooms degrade freshwater ecosystems and threaten drinking-water supply worldwide. Monitoring
acts on chlorophyll-\textit{a} (\chl), and because a bloom is a patch of water, it needs \chl{}
resolved across the whole lake. In-situ stations carry the \chl{} \emph{level} yet see little of the
surface, while ocean-colour satellites offer clues to its \emph{shape} at absolute values unreliable
over turbid inland water. We introduce \textbf{BloomField}, a benchmark for whole-lake \chl{} field
reconstruction in this \emph{trusted-sparse $\times$ biased-dense} regime: three eutrophic lakes, two
satellite products, $2.1\times10^5$ scene--station records, and about twenty methods. With no dense
truth, the protocol separates station skill from agreement with satellite gradients. The second
satellite is held out in the single-satellite setting and is an input in the two-satellite setting.
Per-location fusion reaches dual-satellite proxy agreement up to $+0.29$.
In six matched U-Net comparisons, the mean gain in GOCI gradient agreement above its permutation
baseline was $+0.79$, with little change in raw Sentinel-3 correlation.
The deliverable is a reconstructed field with a station-anchored risk map.
In retrospective station tests, the fixed alarm met its nominal miss target on two lakes at high
false-alarm rates and missed the target on the third. The protocol can help evaluate spatial
reconstruction in other monitoring settings that combine sparse direct measurements with dense,
biased observations.
\end{abstract}

\begin{links}
\link{Code}{https://github.com/ALH84007/bloomfield-code/tree/v0.1.1}
\link{Dataset}{https://huggingface.co/datasets/ALH84001/bloomfield/tree/0d4ebf2afea5d9c9adea98c08579681b43b5e03b}
\end{links}

\section{Introduction}

Algal blooms degrade freshwater ecosystems and threaten drinking-water supply in a growing number of
lakes worldwide \citep{wang2025blooms}, and over a drinking-water intake they release hepatotoxic
microcystins that can force a supply closure. Monitoring programmes act on chlorophyll-\textit{a}
(\chl), the routine bloom indicator, whose action thresholds trigger management ($12$\,mg\,m$^{-3}$,
and a higher-risk $24$ \citep{chorus2021}). A bloom is a patch of water spreading across hundreds of
square kilometres, so what a manager acts on is \emph{where} biomass is building over the whole lake
\citep{yu2026habs}. The two errors are not symmetric: a false alarm costs an inspection, a missed
bloom a possible drinking-water event. Two observation
sources measure \chl{} and neither meets this need alone: sparse in-situ stations read the
concentration accurately but see almost none of the lake \citep{lehmann2021patchiness}, while
ocean-colour satellites image the whole surface yet infer \chl{} from reflectance, unreliably over
the turbid inland water where blooms develop \citep{giardino2025acix}. A trustworthy whole-lake
bloom-intensity field therefore requires fusing the two rather than choosing between them.

The two sources provide different evidence. Stations reference the \chl{} \emph{level} where they
fall, while satellite gradients provide a proxy for \emph{shape} even where absolute satellite values
are unreliable. We call this the \emph{trusted-sparse $\times$ biased-dense}
regime, and it asks for a whole-lake field that takes its level from the points and its structure
from the dense covariate. The problem in this form was posed to us by the manufacturer of the automatic in-situ analysers
behind the station network, instruments built to flag the thresholds above, working with the
water-quality authority that runs the monitoring programme and acts on those thresholds. That
authority identified a whole-lake picture of where biomass is building, not a single station's
value, as what it needed. The benchmark was assembled by a team spanning computational science,
environmental systems engineering, satellite remote sensing, and water-quality instrumentation.

Posing the problem this way makes the evaluation harder than the reconstruction. Truth exists only
at the stations, so a reconstruction that merely reproduces the satellite's spatial pattern will
appear to have recovered structure, and a small number of gauges can neither confirm nor deny that at
fine scale. A credible evaluation must therefore ask two things: does the reconstruction agree with
the trusted stations, and does its structure agree with a \emph{second} satellite in the
scenes where the two disagree? No existing benchmark is built to answer them, because available
resources either keep truth pointwise or supply a dense reference that is itself trusted, leaving the
biased-dense case unaddressed (Section~\ref{sec:related}).

\paragraph{Contributions.} (1)~\textbf{BloomField}, a multi-lake benchmark and code library for
whole-lake \chl{} field reconstruction in this regime, covering three eutrophic lakes over
$2021$--$2024$, two ocean-colour satellite products, about $2.1\times10^5$ scene--station
records, and about twenty methods from classical interpolation to diffusion. The linked repositories
provide the code, data card and asset-specific access information (Appendix~\ref{app:data}). (2)~An \emph{evaluation
protocol} for a field with no dense truth. Each axis is read against a null measured on these data.
A controlled intervention shows why multiple references are needed: a gradient-matching loss gains
$+0.79$ against the sensor it optimises against without a comparable gain on the second sensor.
(3)~A \emph{deliverable}, a field with a station-anchored uncertainty scale and a bloom-risk map, paired
with offline station alarm evaluation that reveals the limits under regime drift.

\section{Related Work}
\label{sec:related}

\paragraph{Datasets pair the two sources, but not for field reconstruction.} Chlorophyll-\textit{a}
is the standard bloom indicator \citep{schaeffer2024}, and the two sources that measure it
are used apart. Public resources bringing them together are almost all \emph{match-ups}, an in-situ
sample and its co-located pixel, compiled to validate a retrieval rather than to reconstruct a
field. GLORIA curates $7{,}572$ spectra across $450$ water bodies \citep{gloria2023}, and
synchronous ground campaigns \citep{zhai2024}, single-lake records \citep{schutt2022,tanner2025},
and atmospheric-correction inter-comparisons \citep{acixaqua2021,giardino2025acix} share the same
pointwise target. Where dense reconstruction \emph{is} benchmarked the setting differs.
Spatiotemporal fusion blends two satellites of differing resolution with no in-situ component,
borrowing detail from a sensor already trusted for it \citep{li2020stf,yue2024}, Earth-observation
suites classify under dense labels \citep{sustainbench,geobench}, and sparse-to-dense reconstruction
elsewhere carries no dense covariate \citep{ignnk,imputeformer}. To our knowledge no public
benchmark pairs a sparse trusted network with a value-biased dense satellite and scores a whole-lake
field where no dense truth exists (Appendix~\ref{app:bench_survey}).

\paragraph{Reconstructing a dense field.} Methods that output a dense reconstruction differ in how
they admit the satellite. \emph{Station-only} methods interpolate the gauges, from kriging and
Gaussian processes to inductive graph kriging
\citep{ignnk,darkfarseer,increase2023}, and covariate-aware kriging admits a dense predictor only
under an unbiased-up-to-a-trend assumption that inland satellite chlorophyll violates. \emph{Early
fusion} appends the satellite per-location \citep{ignnk,mmgn} or as a whole-map raster channel
\citep{fno,perceiverio}, \emph{intermediate fusion} merges a station-graph and a satellite-image
branch \citep{ggnet,vnnet}, and \emph{generative} models learn a field prior conditioned on the
observations \citep{pristi,diffrecon,lipman2023,sda,evensen2003}. Reconstruction from the
dense product alone \citep{beckers2003} introduces no trusted values. Statistical spatial fusion
\citep{wilkie2019} comes closest, treating the dense field as biased and fusing it with the sparse
accurate source, but it fits a single reconstruction and validates only against held-out points.
Most of these methods were built for one modality or one dense source, and those that do combine
both estimate a scalar index rather than a field \citep{si2025eutrophication}.

\paragraph{Evaluating a field without dense truth.} Satellite products are validated by match-up
analysis \citep{bailey2006,acixaqua2021} and spatial models by blocked cross-validation
\citep{roberts2017}, both certifying only where in-situ points fall. Triple collocation would use a
third source but assumes mutually independent errors that co-calibrated products strain
\citep{gruber2016}. Proper scoring rules evaluate predictive distributions. Conformal methods
provide marginal coverage or control expected risk under their respective assumptions
\citep{vovk2005,angelopoulos2023,angelopoulos2024}. Distribution-free conditional coverage has
fundamental limits \citep{barber2021}. Nor are the nulls where they appear, since two fields sharing a lake mask
correlate before any signal \citep{clifford1989} and leave-one-out induces an exact negative
identity in the pairwise quantities a structure metric uses \citep{austin2025}. What remains
unsettled is how to judge the \emph{interior} structure of a reconstruction when the only dense
reference is value-biased, a question sharpened by the distortion--perception trade-off
\citep{blau2018} and by calls for honestly-bounded assessment of AI in social-impact settings
\citep{aisi_eval2025}.

\section{Field Reconstruction}
\label{sec:task}

Over a spatial domain $\Omega$, the goal is a dense field $\mu:\Omega\!\to\!\mathbb{R}_{\ge0}$
estimated from a sparse set of trusted point observations $S=\{(x_i,y_i)\}_{i=1}^{n}$ together with
a dense but biased covariate field $g$ on its valid support $\Omega_g\subseteq\Omega$. The two
sources provide different evidence for the level and the shape,
\begin{equation}
\underbrace{y_i \;\approx\; \mu(x_i)}_{\text{points: the \emph{level}}}
\qquad
\underbrace{\nabla g}_{\text{covariate: \emph{shape} proxy}}
\label{eq:trust}
\end{equation}
so the points reference the magnitude of $\mu$ where they fall. Agreement with the covariate's
\emph{gradients} measures proxy consistency. The trust in the points is relative to the
covariate, whose absolute values we show carry no usable information about concentration for the
standard operational Level-2 products we study (Section~\ref{sec:benchmark}), a claim we scope to
those products since red-edge and NIR indices tuned for turbid inland water may carry more.
Structure is therefore assessed on $\nabla$, never on the raw covariate.

No dense ground truth exists, so a single-valued reconstruction cannot be verified between the
points. The deliverable is therefore a predictive distribution, a field $\mu$ with a per-pixel
uncertainty scale $\sigma$, from which a decision reads $P(\chl(x)\!\ge\!\theta)$ at a threshold $\theta$
the application sets, and the same sparsity fixes the evaluation contract before any result is seen
(Section~\ref{sec:eval}).

\begin{figure*}[!t]
\centering
\includegraphics[width=6.60in]{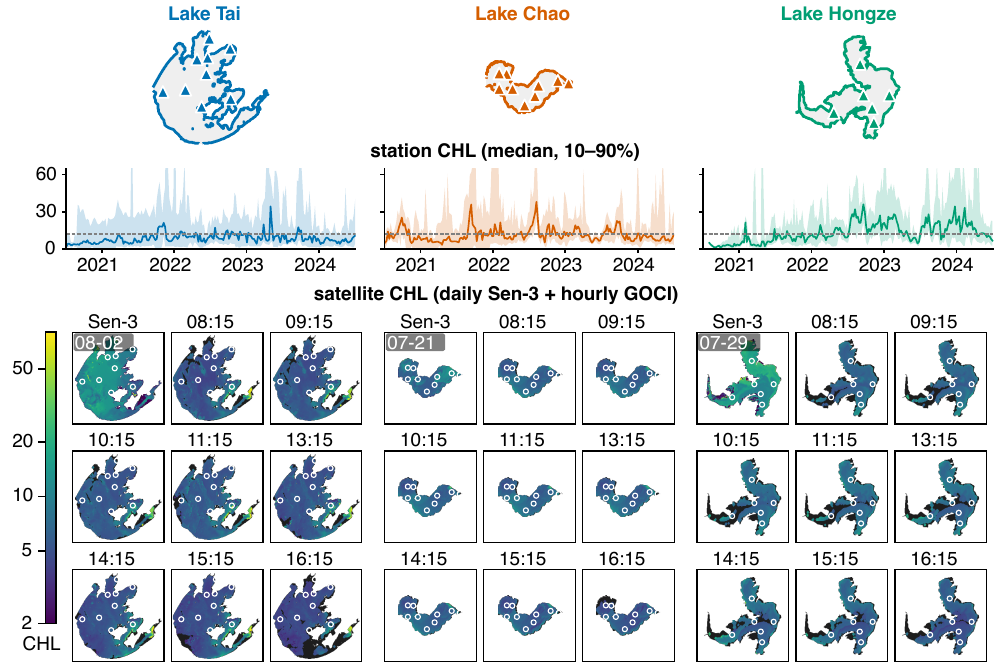}
\caption{BloomField at a glance (columns: the three lakes). \emph{Top:} the station map, drawn at true relative lake size (median nearest-neighbour spacing in Table~\ref{tab:lakes}). \emph{Middle:} station \chl{} over $2021$--$2024$ (median and $10$--$90\%$ band; dashed line the $12$\,mg\,m$^{-3}$ action threshold). \emph{Bottom:} one bloom day's satellite \chl{}, a single daily Sentinel-3 scene (dated) and eight hourly GOCI scenes, on a shared log scale and a common ${\sim}300$\,m grid.}
\label{fig:overview}
\end{figure*}

\section{The BloomField Benchmark}
\label{sec:benchmark}

BloomField pairs one in-situ network with two ocean-colour satellite products on three eutrophic
lakes in eastern China over $2021$--$2024$, with $5$ to $9\times10^4$ indexed scene--station records
per lake (Figure~\ref{fig:overview}, Table~\ref{tab:lakes}). The reported results use each lake's
archived scene--station index (Appendix~\ref{app:data}).
Chronological splits train through $2023$, validate in $2024$\,H1 and test in $2024$\,H2
\citep{roberts2017} (Appendix~\ref{app:leakage}).

\begin{table}[t]
\centering\small
\setlength{\tabcolsep}{3pt}
\begin{tabular}{@{}lccccccc@{}}
\toprule
Lake & $n$ & Sp. & Miss & GOCI & Sen-3 & $\ge$12 & $\ge$24 \\
     &     & (km)&      &       &       &         &         \\
\midrule
Tai    & 9 & 12.6 & 8\% & 6.6\% & 33\% & 33\% & 13\% \\
Chao   & 9 & \phantom{0}7.8 & 1\% & 6.7\% & 33\% & 40\% & 14\% \\
Hongze & 6 & 11.2 & 6\% & 6.2\% & 34\% & 45\% & 18\% \\
\bottomrule
\end{tabular}
\normalsize\caption{Per-lake summary over $2021$--$2024$. $n$ is the station count and \emph{Sp.}
their median nearest-neighbour spacing. \emph{Miss} is the fraction of scheduled station readings
absent. \emph{GOCI} and \emph{Sen-3} give the mean fraction of lake pixels with a valid retrieval
per scene. $\ge$12 and $\ge$24 are the fraction of match-up readings at or above each action
threshold (mg\,m$^{-3}$). Full-record rates, grid geometry, and split sizes are in
Appendix~\ref{app:data}.}
\label{tab:lakes}
\end{table}

\textbf{In-situ stations.} The sparse source is a network of automatic in-situ analysers reporting
surface \chl{} on a fixed schedule of roughly four hours, nine stations on Lake Tai and Lake Chao
and six on Lake Hongze. The analyser manufacturer is a project partner. The monitoring agency
reports monthly comparisons with manual samples. Paired records were unavailable to quantify
station measurement uncertainty. Median station \chl{} is $7.0$, $9.8$ and $10.3$\,mg\,m$^{-3}$ on the three lakes, with
$2$ to $4\%$ of readings at or above $50$\,mg\,m$^{-3}$. Adjacent stations are $8$ to $13$\,km
apart, roughly $30$ to $50$ satellite pixels, so most of each lake is unobserved.

\textbf{GOCI and Sentinel-3.} The dense sources are the operational Level-2 chlorophyll products of
two satellites, used as issued with no retuning. GOCI, on the geostationary GK2B platform, images
each lake at about $250$\,m up to eight times per daylight day and inherits the retrieval lineage of
the first-generation instrument \citep{ryu2012}. Sentinel-3 carries OLCI \citep{donlon2012}, and we
use its Water Full Resolution neural-network product \citep{doerffer2007} at about $300$\,m with a
one-to-two-day revisit. The instruments and retrievals differ, making Sentinel-3 a separate
reference when it is held out in C2. Across the $209{,}696$ indexed scene--station records,
GOCI is valid at the target pixel in $4.7/8.3/9.3\%$ and Sentinel-3 in $26.7/31.3/34.0\%$
(Tai/Chao/Hongze). GOCI is absent from the whole lake in $64.2/71.6/66.8\%$ of records.
These are record-level rates; Table~\ref{tab:lakes} gives mean scene coverage. Each field enters scene-normalised, a
direction-preserving transform (Appendix~\ref{app:configs}).

\begin{figure}[!t]
\centering
\includegraphics[width=\columnwidth]{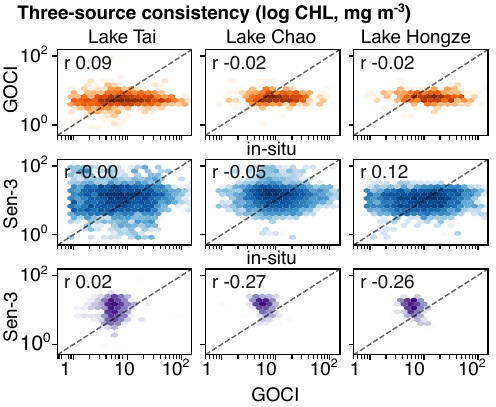}
\caption{Pairwise source comparison in absolute concentration (columns: lakes; rows: in-situ vs GOCI, in-situ vs Sentinel-3, GOCI vs Sentinel-3). Log--log density of station-pixel match-ups with the log Pearson $r$ and the $1{:}1$ line; the station-satellite pairs sit near zero and the two satellites do not positively agree (weak negative correlation on Lake Chao and Lake Hongze). Robustness in Appendix~\ref{app:matchup}.}
\label{fig:corr}
\end{figure}

\paragraph{Comparing the three sources.} In the archived station-pixel pairs (Figure~\ref{fig:corr}),
station--satellite correlations are weak ($|r|\le0.13$ in log space). Correlation between the satellite
products is near zero on Lake Tai and approximately $-0.27$ on Lake Chao and Lake Hongze.
No station-satellite coefficient reaches $0.18$ under a stricter
Bailey--Werdell $N\times N$ protocol with homogeneity filters and rank statistics
(Appendix~\ref{app:matchup}). Agreement in spatial pattern is also weak: each satellite's inter-station gradient reverses sign
against the stations in $45$ to $57\%$ of scenes, and the two satellites agree only at $r\approx0.02$
to $0.04$. Weak agreement persists in satellite pairs acquired less than an hour apart
(Appendix~\ref{app:matchup}).

\section{Methods and Evaluation Protocol}
\label{sec:methods}

\subsection{Models}
\label{sec:models}

\paragraph{What is held fixed.} Models share the per-lake grid, station alignment index, temporal
splits and evaluation protocol, while retaining method-specific training objectives
(Appendices~\ref{app:training}--\ref{app:models}). The target station's value and its own history
are excluded from the input.

\paragraph{Input configurations.} Four configurations add the two sources in turn. \textbf{C1} gives
the other stations only, \textbf{C2} adds GOCI, \textbf{C3} adds Sentinel-3 as a second
dense field, and \textbf{C4} adds a $W{=}12$ window of prior GOCI frames and neighbour-station
readings, never the target's own history. Configuration comparisons describe the effect of adding
each input set to the corresponding trained model.

\paragraph{Where the dense source enters.} We benchmark about twenty methods from the families of
Section~\ref{sec:related}, with the roster and per-method adaptations in Appendix~\ref{app:models}.
One distinction within early fusion carries the results. \emph{Per-location} injection ties each
output to the satellite value at that same location, as graph node features or per-coordinate
conditioning in an implicit field, whereas \emph{whole-map} injection stacks the field as a raster
channel and lets convolution or attention mix it across space, so the covariate no longer reaches
the output registered to the location it describes.

\paragraph{An optional structure loss.} Two whole-map backbones (U-Net and FNO) support a
level-invariant cosine loss between the Sobel gradients of the predicted and sensor fields at C2 to
C4, weighted by $\lambda$. It is included not as a proposed method but as the benchmark's only
intervention (Section~\ref{sec:lambda}). The reported runs use a direct station Huber loss and,
when enabled, an ungated GOCI Sobel cosine loss. Sentinel-3 enters neither input nor loss in C2 and
is an input in C3 (Appendix~\ref{app:training}).

\subsection{Evaluation Protocol}
\label{sec:eval}

\paragraph{Station value and field structure.} Truth is available only at the sparse stations, so we
score at held-out stations under leave-one-out, reading the full field at the withheld station's
pixel with a common predictive scale $\sigma$ from a temporally blocked two-fold cross-fit.
\emph{Station value} is how close the field is to the trusted level, a skill score in $\log1p$ space
against the per-station climatology $\bar y$:
\begin{equation}
V = 1-\frac{\mathrm{RMSE}(\mu)}{\mathrm{RMSE}(\bar y)}
\label{eq:value}
\end{equation}
with $\mathrm{RMSE}(f)^2=\tfrac1n\sum_i\big(\log1p\,f(x_i)-\log1p\,y_i\big)^2$. With a common scale,
the CRPS and RMSE ranks agree closely on these data (Appendix~\ref{app:metrics}). The station-based
structure score $r_\text{struct}$ measures the correlation of predicted and observed inter-station contrasts:
\begin{equation}
r_\text{struct}=\operatorname{corr}\big(\hat\mu_i-\hat\mu_j,\ \hat y_i-\hat y_j\big)
\label{eq:rstruct}
\end{equation}
pooled over station pairs $i<j$ and scenes, with $\hat{\cdot}$ the anomaly from per-station
climatology. Below the station scale we require agreement with \emph{both} satellites: the corroborated
structure is the minimum over the two sensors of gradient agreement net of its floor:
\begin{equation}
S_\text{both}=\min_{k}\big(r_\text{grad}^{(k)}-\varphi^{(k)}\big)
\label{eq:both}
\end{equation}
where $r_\text{grad}^{(k)}=\operatorname{corr}\!\big(\lVert\nabla\mu\rVert,\lVert\nabla g^{(k)}\rVert\big)$
over the valid pixels for sensor $k$ and $\varphi^{(k)}$ is its permutation floor. The minimum
measures proxy agreement with both products. It cannot establish concentration accuracy between
stations. Sentinel-3 provides a withheld cross-source check in C2. In C3 it measures consistency
with a model input. The sensors agree only weakly on fine-scale gradients
($r_\text{grad}\!\approx\!0.02$, Appendix~\ref{app:extended}); a gain on one sensor can therefore
fail to transfer to the other (Section~\ref{sec:lambda}).

\paragraph{Other metrics and reporting.} The bloom decision is an exceedance Brier skill at
$\theta=12$\,mg\,m$^{-3}$ \citep{chorus2021} with an economic-value curve, and MSDR${\to}1$ checks
that $\sigma$ is correctly scaled. Both are calibration diagnostics rather than ranks, since a
station imputer that emits no field can attain them. Every axis is read against a measured, lake-dependent null (the anomaly-corrected structure null is $+0.24/-0.50/-0.51$; $r_\text{grad}$ is reported as excess over its permutation floor). Level and structure scores are reported separately. Comparisons across method families are descriptive. Null derivations, bootstrap settings, history masking, and the case against triple collocation are in Appendix~\ref{app:metrics}.

\section{Experiments}
\label{sec:exp}

Every method follows the protocol of Section~\ref{sec:eval} on all three lakes. Station scores use
seed-mean predictions. Satellite scores average scene medians across seeds, with support that
can differ by model. Resampling summaries are described in Appendix~\ref{app:metrics}.
Most methods have three seeds. Diffusion seed budgets differ by lake, so the
per-row $n_s$ in the appendix is the count averaged. The Value leaders exceed their runners-up by
$0.034$, $0.004$ and $0.008$, gaps within the models' across-seed spread (Appendix~\ref{app:results}).

\subsection{Different models lead on the level and on the shape}
\begin{figure}[!t]
\centering
\includegraphics[width=\columnwidth]{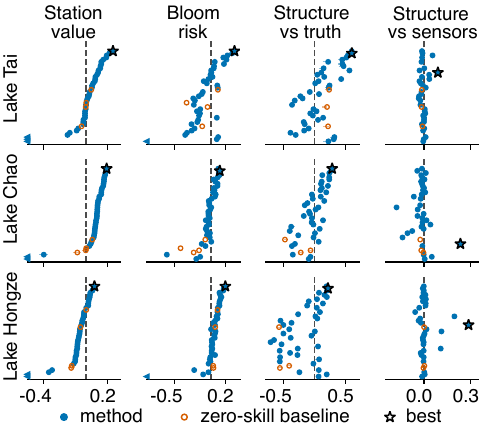}
\caption{Scores by lake (rows) and evaluation axis (columns). Each method keeps a fixed vertical slot ordered by station Value. Dashed lines mark zero. Stars indicate the largest score (Tables~\ref{tab:full_tai}--\ref{tab:full_hongze}); open symbols mark reference methods and $\blacktriangleleft$ marks off-range points. Bars show Value intervals and archived descriptive station-contrast ranges.}
\label{fig:capability}
\end{figure}

On the level, value skill over per-station climatology (Eq.~\ref{eq:value}) peaks at $0.250$, $0.191$ and $0.077$,
attained by configurations that gain little from the satellite (Figure~\ref{fig:capability}). These are a station-only C1 interpolator on Lake Tai, a temporal C4
model on Lake Hongze, and on Lake Chao a C3 U-Net at $\lambda{=}0$ that only ties its own C1
(Section~\ref{sec:config}). Point concordance is low but not zero (best three-seed $\mathrm{CCC}$ up to $0.44$). A per-station
climatological guess is already close on the level, so the contribution of a field must lie in the
shape.

On the shape, coarse structure against station truth is recoverable, with $r_\text{struct}$ (Eq.~\ref{eq:rstruct}) up to
$0.60$, $0.29$ and $0.22$. Structure that \emph{both} satellites agree on, net of each sensor's
floor (Eq.~\ref{eq:both}), is scarce. Only one to four of the $37$ field-emitting configurations clear $+0.05$ in any
lake and $23$ to $29$ fall below zero, with the remainder just above it. The corroborated-structure
leaders are \texttt{mmgn} and \texttt{ignnk} at C3, the configurations given both satellites without
a gradient loss, with \texttt{ignnk} leading two lakes ($0.234$, $0.286$).

The leading configurations differ across metrics. The station Value leaders have dual-satellite
scores of $-0.014$, $-0.014$ and $-0.002$. The dual-satellite leaders have Value scores of
$0.111$, $0.042$ and $-0.045$. Appendix~\ref{app:operating} describes the field choice and station anchoring.

\subsection{What each configuration adds (C1--C4)}
\label{sec:config}
The ladder of Section~\ref{sec:models} separates what each source contributes, consistently across
lakes (per-architecture detail in Appendix~\ref{app:results}). \emph{Station Value was generally lower in C3 than in C1.}
Scores fell for four to five of six matched architectures per lake, with mean changes of
$-0.011$, $-0.038$ and $-0.028$. On the same test rows within each stratum,
IGNNK C2 minus C1 Value for GOCI-empty/present scenes is $-0.065/-0.061$ on Tai,
$-0.003/-0.007$ on Chao, and $+0.043/+0.034$ on Hongze. These compare separately trained models.

\emph{Dual-satellite agreement improves with C3 for per-location fusion.} The C3 minus C1
corroborated-score changes are $+0.068$, $+0.251$ and $+0.293$ for \texttt{ignnk}, and $+0.087$,
$+0.052$ and $+0.112$ for \texttt{mmgn}. Absolute C3 scores and their intervals are reported in
Table~\ref{tab:both_ci}. \texttt{ggnet} and \texttt{perceiver} do not move
($|\Delta|\le0.023$) because they make little use of the input, while \texttt{unet}'s GOCI agreement rises
to $0.72$--$0.91$ yet its corroborated score \emph{falls}, over-fitting one sensor from the inputs
alone.

\emph{Temporal context (C4) helps only the drifting lake.} The $W{=}12$ history does not improve
Lake Tai or Lake Chao but lifts the Lake Hongze C3-to-C4 architecture-mean station value from
$-0.02$ to $+0.02$. Hongze is the lake whose bloom regime drifts, its station bloom rate climbing from
$11\%$ of readings in $2021$ to $63\%$ in $2024$ while Tai and Chao only oscillate
(Appendix~\ref{app:operating}). Its
C4 leader is \texttt{perceiver}, one of the architectures that makes little use of the satellite, so the
gain plausibly reflects neighbour-station history rather than better field reconstruction; the two
are not separated here.

\subsection{Dual-satellite agreement by fusion strategy}
\label{sec:fusion}
\begin{figure}[!t]
\centering
\includegraphics[width=3.29in]{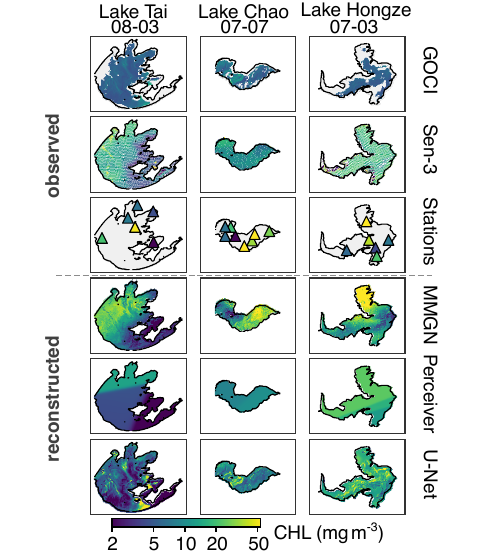}
\caption{Observed inputs vs.\ reconstructed fields, one bloom scene per lake (columns). \emph{Top:} GOCI field, daily Sentinel-3 field, and stations (triangles coloured by the median of station readings indexed to that GOCI scene date). \emph{Bottom:} one C3 model per structure regime, MMGN fusing the inputs into a localised bloom, Perceiver smoothing it into a gradient, and U-Net copying GOCI's texture with inflated values. All panels share one log colour scale (bar at the foot); grey is outside the retrieval or the lake mask.}
\label{fig:regimes}
\end{figure}

The C3 configurations show several patterns of agreement after subtracting each sensor's floor
(Appendix~\ref{app:results}, with reconstructed fields in
Figure~\ref{fig:regimes}). The gradient-loss CNNs (\texttt{unet}, \texttt{fno} at C3 with
$\lambda=0.5$) score $0.70$ to $0.91$ above the GOCI floor. Agreement with Sentinel-3 is weaker;
for U-Net it is $-0.18$ on Lake Chao. The matched U-Net ablation tests the contribution of the loss
(Section~\ref{sec:lambda}). A second group, \texttt{ignnk} and \texttt{mmgn} at C3,
agrees weakly with \emph{both} sensors and uses no gradient loss. A third, including the
station-value leaders such as \texttt{perceiver}, agrees with neither sensor above chance, its shape
changing little from C1 to C4.

The groups differ in how the satellite enters the model (Section~\ref{sec:models}). Among the
tested C3 configurations, agreement across lakes is strongest with injection \emph{per location}, as graph
node features (\texttt{ignnk}) or as coordinate conditioning in an implicit field (\texttt{mmgn}),
with mean scores of $+0.191$ (\texttt{ignnk}) and $+0.079$ (\texttt{mmgn}). Other configurations
have positive intervals in individual lakes, including FNO on Hongze, flow matching on Chao and
U-Net ($\lambda=0$) on Tai (Table~\ref{tab:both_ci}). The generative family's failure mode, dense-sensor texture without the
level or the calibration, is detailed in Appendix~\ref{app:results}.

\texttt{ignnk} and \texttt{ggnet} both use graph backbones and differ in fusion
(per-node injection vs.\ two-branch merge). \texttt{ignnk} outscores
\texttt{ggnet} in all three lakes ($+0.054$, $+0.234$, $+0.286$ against near-zero). A direct average of
the two satellite products also scores above the permutation floor on its own set of eligible scenes
(Appendix~\ref{app:extended}).

\subsection{Over-fitting a single reference: a controlled ablation}
\label{sec:lambda}
The preceding comparisons are observational, so the gradient-structure loss supplies a pre-specified intervention. Implemented for \texttt{unet} and \texttt{fno}, it gives \texttt{unet} matched runs at $\lambda=0$ and $\lambda=0.5$, C2 and C3, in all three lakes, six pairs (one architecture; the effective units are the three lakes, since C2 and C3 share architecture and data) differing only in whether the loss rewards matching GOCI's gradient field.

Enabling the loss raises agreement with GOCI in \emph{six of six} pairs, by a mean of $+0.790$. It
lowers station value in \emph{five of six} ($-0.065$ mean), lowers truth-anchored structure in five
of six ($-0.084$). Agreement over the \emph{Sentinel-3} permutation floor falls by $0.085$ on average,
while the raw Sentinel-3 correlation changes little (about $-0.006$). Sentinel-3 is outside the
loss in both configurations (Table~\ref{tab:lambda}). The mean change in the dual-satellite proxy score was $-0.073$.

The intervention shows how optimising against one proxy can lift its own score without a matching
gain on the second. The drop already shows on the satellite-free station-contrast axis ($-0.084$),
so a protocol scoring station structure can flag it with one satellite. Scoring only the optimised
sensor would have recorded this as the benchmark's largest improvement.

\begin{table}[t]
\centering\small
\setlength{\tabcolsep}{3pt}
\begin{tabular}{@{}lrrrrr@{}}
\toprule
$\lambda{:}0\to0.5$ & $\Delta$Val & $\Delta r_\text{str}$ & $\Delta$Both & $\Delta$GOCI & $\Delta$S3 \\
\midrule
up / down (of 6) & 1/5 & 1/5 & 1/5 & \textbf{6/0} & 1/5 \\
mean             & $-0.065$ & $-0.084$ & $\mathbf{-0.073}$ & $\mathbf{+0.790}$ & $-0.085$ \\
\bottomrule
\end{tabular}
\normalsize\caption{Enabling the gradient-structure loss in six matched \texttt{unet} runs (three
lakes $\times$ C2, C3), every entry a difference between settings. GOCI and S3 are excess scores over
their permutation floors. The GOCI score increases in all six comparisons, while the mean \emph{Both}
score decreases by $0.073$. Per-lake rows are in Appendix~\ref{app:results}.}
\label{tab:lambda}
\end{table}

\paragraph{Repeatability of GOCI gradients.} Two same-sensor observations of the same field agree
$+0.21$, $+0.21$ and $+0.19$ above the permutation floor, decaying as the acquisition gap widens
(Appendix~\ref{app:extended}), so the retrievals contain repeatable spatial patterns. Their relation
to \chl{} at the scale between stations remains unverified.

\section{Discussion}
\label{sec:discussion}

\subsection{The deliverable}
\begin{figure}[!t]
\centering
\includegraphics[width=3.29in]{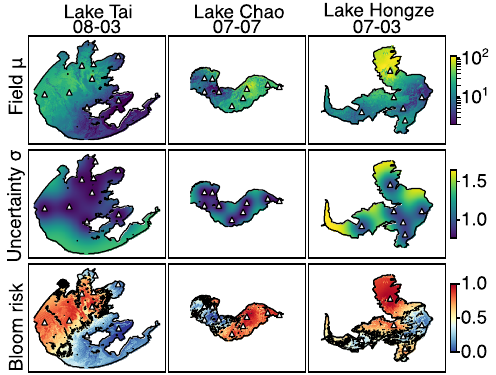}
\caption{The deliverable (columns: the three lakes, dated; the same scenes as Fig.~\ref{fig:regimes}). \emph{Rows:} (a)~field $\mu$ (MMGN, C3); (b)~heuristic uncertainty scale $\sigma$, small near the stations ($\blacktriangle$) and growing into the ungauged interior; (c)~bloom risk $P(\chl>12)$ from $\mu$ and $\sigma$, with the $0.5$ contour.}
\label{fig:deliverable}
\end{figure}

We use the isotropic \texttt{mmgn} C3 field $\mu$ to derive a heuristic uncertainty scale $\sigma$ and
a bloom-risk map $P(\chl\ge\theta)$ (Figure~\ref{fig:deliverable}). Its dual-satellite point estimates
were positive on all three lakes. Appendix~\ref{app:operating} describes the field selection and
decision costs. The map sets $\sigma(x)=\sigma_{\rm station}[1+0.8v(x)]$,
where $v(x)$ is the normalised kriging variance and the factor $0.8$ is fixed heuristically.
In the original offline station assessment, miss rates were about $3/5/46\%$ and false-alarm rates
$77/86/74\%$ (Tai/Chao/Hongze), at a nominal $10\%$ miss target. Same-day Sentinel-3 inputs can
postdate the GOCI scene. The assessment is retrospective and a chronological split alone does
not establish the assumptions of a conformal guarantee (Appendix~\ref{app:operating}).

\subsection{Limitations}
The held-out test covers the second half of 2024 at six to nine stations per lake across three lakes.
Satellite proxy scores leave between-station precision
unverified. The matched over-fitting result applies to U-Net (Section~\ref{sec:lambda}); whether
it extends to per-location conditioning remains open. Some configurations have positive Brier
skill against the training-period station base rate. The test-period base-rate comparison does
not show positive skill, so we use the risk map to prioritise follow-up sampling.

\subsection{Future work}
A higher-resolution or lake-tuned retrieval would give the corroboration check a stronger reference (a red-edge index such as MCI already carries in-situ-tracking value the operational product lacks, Appendix~\ref{app:matchup}). A conditional predictive scale, saying \emph{where} the error is large, would turn the interior into an interval. Since the inputs are already reported feeds plus two free satellite products, an operational pilot needs no new instrumentation, extending the managing authority's existing decision workflow rather than building a new one, to test whether the envelope and the fuse-per-location lesson hold beyond these three lakes.

\section{Conclusion}
We formalised whole-lake chlorophyll reconstruction as a \emph{trusted-sparse $\times$ biased-dense}
problem. BloomField benchmarks about twenty methods across three eutrophic lakes, two satellite
products and $2.1\times10^5$ scene--station records.

The configurations that lead on station Value differ from those that lead on dual-satellite
agreement, so we report station accuracy, station contrasts and proxy agreement separately.
Among the learned C3 configurations tested, per-location fusion with IGNNK and MMGN gave the
strongest cross-lake agreement with both satellite products. C3 uses both products as model
inputs. In six matched U-Net comparisons, the GOCI gradient loss raised GOCI agreement by an
average of $0.79$, with little change in raw Sentinel-3 correlation. Station Value and station
contrast scores each fell in five of the six comparisons.

The MMGN-C3 reconstruction and its station-anchored uncertainty scale illustrate how a bloom-risk map
can guide follow-up sampling. In retrospective station replay, the fixed alarm met the nominal miss
target on Tai and Chao at high false-alarm rates. It missed about $46\%$ of bloom events on Hongze.
The same evaluation problem arises wherever sparse reference observations are combined with dense,
biased inputs.

\section*{Ethical Statement}
BloomField analyses environmental monitoring records and satellite observations. The bloom-risk maps
are intended to guide follow-up sampling. Operational use requires prospective evaluation of missed
blooms and false alarms.

\section*{Acknowledgments}
This work was supported by the National Science Fund for Distinguished Young Scholars of China (52425005), the General Program of the National Natural Science Foundation of China (52370189), and the Henan Province Major Science and Technology Project (261000320100).

\bibliography{refs}

\clearpage
\appendix
\section*{Appendix}     

\section{Benchmark Survey}
\label{app:bench_survey}

This appendix records the survey behind the claim in Related Work that no public benchmark evaluates
whole-field reconstruction from a trusted-sparse and a biased-dense source.

\paragraph{Scope and criteria.}
We searched for public benchmarks and released datasets satisfying all of: (i) a sparse set of
accurate point observations treated as truth; (ii) a spatially dense covariate over the same domain
whose absolute values are \emph{not} treated as truth; (iii) an output defined over the whole domain
rather than at the observed points; and (iv) an evaluation that scores the spatial structure of that
output, not only its values at the points. Candidates were drawn from three literatures: aquatic
remote sensing (match-up archives and atmospheric-correction inter-comparisons), spatiotemporal
fusion and general Earth-observation benchmark suites, and spatio-temporal kriging and imputation.
Table~\ref{tab:bench_survey} records which criteria each candidate family meets.

\begin{table*}[t]
\centering\small
\setlength{\tabcolsep}{6pt}
\begin{tabular}{@{}lccccc@{}}
\toprule
Benchmark / family & (i) & (ii) & (iii) & (iv) & 2 dense \\
\midrule
GLORIA \citep{gloria2023}                       & \checkmark & --         & --         & --         & -- \\
Satellite-ground \citep{zhai2024}               & \checkmark & --         & --         & --         & -- \\
Single-lake records \citep{schutt2022,tanner2025} & \checkmark & --       & --         & --         & -- \\
ACIX-Aqua \citep{acixaqua2021,giardino2025acix} & \checkmark & --         & --         & --         & -- \\
Spatiotemporal fusion \citep{li2020stf,yue2024} & --         & --         & \checkmark & --         & \checkmark \\
EO suites \citep{sustainbench,geobench}         & --         & \checkmark & \checkmark & --         & -- \\
Kriging \citep{ignnk,imputeformer,increase2023} & \checkmark & --         & \checkmark & --         & -- \\
DINEOF \citep{beckers2003}                      & --         & \checkmark & \checkmark & --         & -- \\
\textbf{BloomField (ours)}                      & \checkmark & \checkmark & \checkmark & \checkmark & \checkmark \\
\bottomrule
\end{tabular}
\normalsize\caption{Adjacent benchmarks against the four criteria of this appendix, plus whether two dense
sources are present. Match-up archives supply trusted points but score a per-pixel value.
Earth-observation suites supply dense inputs \emph{and} dense labels, so truth is not sparse.
Kriging and imputation benchmarks keep truth sparse but carry no dense covariate. Spatiotemporal
fusion is the closest on the input side and is the row that needs care: it does use two dense
sensors, but it has no trusted sparse source, and its two sensors are both inputs to be blended,
one of them trusted for fine detail, rather than independent references that corroborate each
other. The recurring gap is (iv).}
\label{tab:bench_survey}
\end{table*}

\paragraph{Result.}
No candidate meets all four criteria. The recurring gap is (iv): where a field is produced, it is
scored at the observed points or against the same dense source used as input, so a reconstruction
that reproduces the input's spatial pattern is not distinguished from one that recovers structure.
This is the gap the protocol of Section~\ref{sec:eval} is built to close.

\section{Dataset Details and Datasheet}
\label{app:data}

This appendix documents the BloomField dataset following the datasheet framework of
\citet{gebru2021datasheets} and the NeurIPS Datasets \& Benchmarks / AAAI social-impact norms. The
benchmark inputs and evaluation entry points are listed in Appendix~\ref{app:repro}.

\paragraph{Motivation.}
BloomField targets whole-lake chlorophyll-\textit{a} (\chl) field reconstruction for
drinking-water algal-bloom nowcasting. The scientific gap it fills is the
\emph{trusted-sparse $\times$ biased-dense} sensing regime: a station network provides local
concentration references, and optical satellite products provide spatial covariates with biased
retrievals and missing pixels. The benchmark supports reconstruction and retrospective evaluation
of a whole-lake field and an illustrative risk map. The authors developed the task with the
manufacturer and operator of the station analysers and with researchers in environmental systems
engineering and ocean-colour remote sensing. The station records were compiled from operational
water-quality monitoring records, and the satellite products from public Level-2 archives.

\begin{figure*}[!t]
\centering
\includegraphics[width=\textwidth]{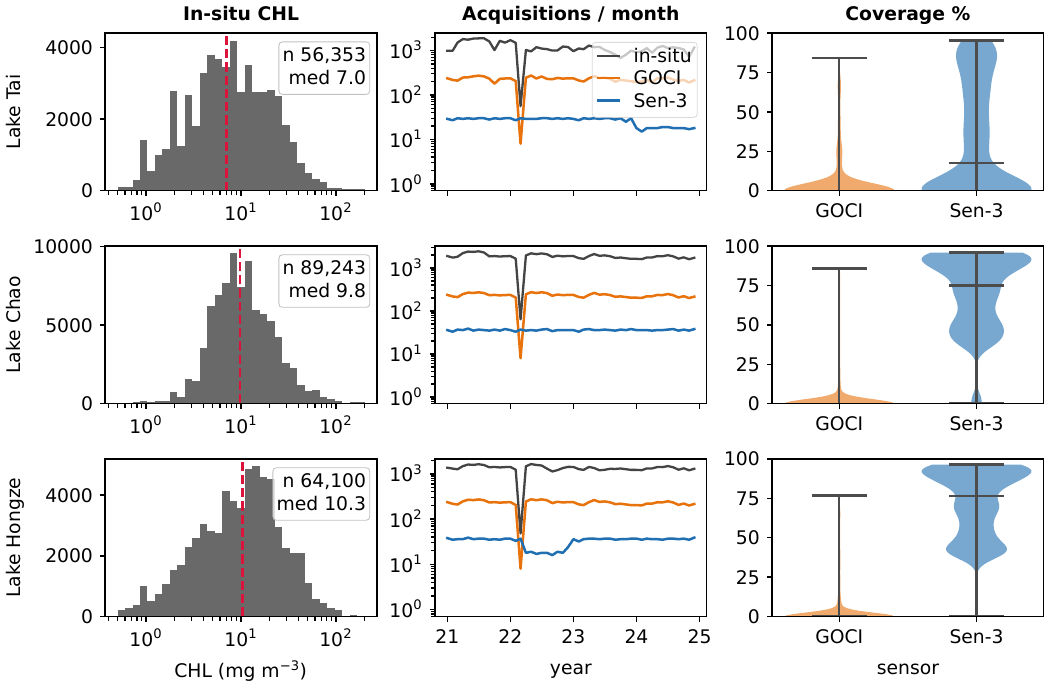}
\caption{Per-lake data characterization (rows: lakes). \emph{Left:} in-situ \chl{} distribution (log scale, median marked). \emph{Middle:} monthly acquisition density of in-situ samples, GOCI scenes, and Sentinel-3 passes. \emph{Right:} per-scene satellite lake-coverage distribution.}
\label{fig:sources}
\end{figure*}

\begin{figure*}[!t]
\centering
\includegraphics[width=\textwidth]{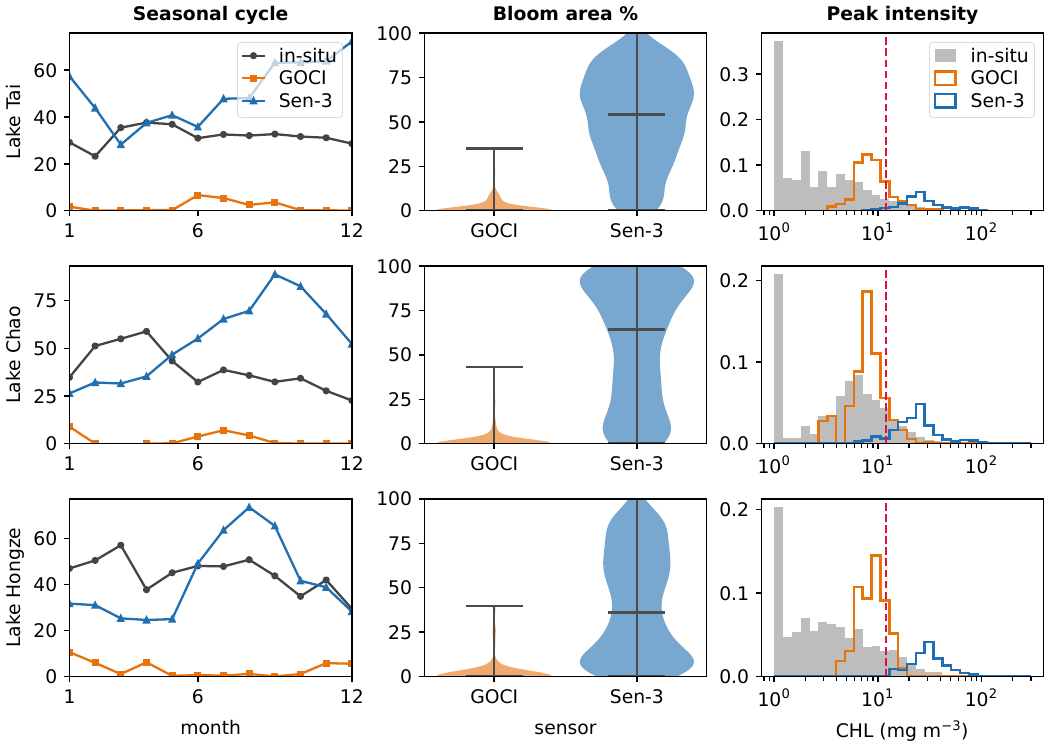}
\caption{Bloom characterization across sources (rows: lakes). \emph{Left:} monthly in-situ bloom frequency vs GOCI and Sentinel-3 bloom area. \emph{Middle:} per-scene bloomed-fraction ($\chl>12$) distribution per sensor. \emph{Right:} per-scene peak \chl{}. The two sensors disagree sharply on both area and peak, GOCI reading far less bloom.}
\label{fig:bloom}
\end{figure*}

\paragraph{Composition.}
Each instance is one \emph{(scene time, station)} record: an indexed in-situ \chl{} reading, the
station's grid location, and the co-registered satellite raster(s) with validity masks for that
scene. Table~\ref{tab:datasheet_full} gives the full per-lake composition: grid geometry, lake-pixel
count, station count, match-up pairs, split sizes, the in-situ \chl{} distribution, bloom and extreme
fractions, median turbidity, and per-sensor scene counts and empty-scene fractions.
Figure~\ref{fig:sources} shows the per-lake in-situ distribution, acquisition cadence, and satellite
coverage, and Figure~\ref{fig:bloom} the bloom seasonality, per-scene bloom area, and peak intensity
across the two sensors. Two bloom base rates can be defined on these data and they differ, so we state both. Over
the \emph{match-up rows} the fraction of readings at or above $12$\,mg\,m$^{-3}$ is $33$, $40$ and
$45\%$ on the three lakes, and above $24$\,mg\,m$^{-3}$ is $13$, $14$ and $18\%$; over the
\emph{full station record}, which is not sampled by satellite overpass, the same fractions are $34$,
$42$ and $50\%$, and $14$, $15$ and $21\%$. Table~\ref{tab:lakes} reports rates on indexed
observations. The Brier skill reference uses each station's event rate in the training window.

\begin{table*}[t]
\centering\small
\setlength{\tabcolsep}{2.5pt}
\begin{tabular}{@{}lccccccccccc@{}}
\toprule
Lake & Grid ($H\times W$) & Lake px & Stns & Pairs & Train/Val/Test & Median & p90 / max & Bloom & Extreme & NTU & GOCI \\
     &                    &         &      &       &                & (mg\,m$^{-3}$) & (mg\,m$^{-3}$) & ($\ge$12) & ($\ge$50) & (med.) & empty \\
\midrule
Lake Tai  & $215\times272$ & 28{,}174 & 9 & 56{,}353 & 43{,}626 / 6{,}328 / 6{,}399   & 7.0  & 27 / 489 & 32.6\% & 2.3\% & 37.6 & 63.8\% \\
Lake Chao & $99\times201$  & 9{,}143  & 9 & 89{,}243 & 68{,}123 / 10{,}528 / 10{,}592 & 9.8 & 28 / 495 & 39.8\% & 3.0\% & 57.4 & 71.8\% \\
Lake Hongze & $189\times241$ & 16{,}372 & 6 & 64{,}100 & 48{,}260 / 7{,}896 / 7{,}944  & 10.3 & 34 / 500 & 45.4\% & 3.8\% & 50.4 & 66.8\% \\
\bottomrule
\end{tabular}
\normalsize\caption{Per-lake dataset composition. Pairs are scene$\times$station match-ups. Splits are
by scene date (train $\le$2023, val 2024\,H1, test 2024\,H2). ``Bloom'' is the fraction of
readings $\ge12$\,mg\,m$^{-3}$; ``Extreme'' $\ge50$; ``NTU'' is median turbidity; ``GOCI empty''
is the fraction of GOCI scenes with no valid retrieval. GOCI scene counts are 10{,}754 (Lake Tai),
11{,}377 (Lake Chao), and 11{,}377 (Lake Hongze). Chao and Hongze share GOCI acquisition times
with separate lake masks. Scene-empty rates here differ from the record-level rates in Section~\ref{sec:benchmark}.
The three lakes carry 1{,}922, 1{,}733, and 1{,}580
Sentinel-3 scenes over the $2021$--$2024$ window (Lake Tai, Lake Chao, Lake Hongze).}
\label{tab:datasheet_full}
\end{table*}

\paragraph{Collection: sources and instruments.}
Each lake joins its sources through one alignment index.
\begin{itemize}[nosep,leftmargin=1.2em]
\item \textbf{In-situ \chl.} Automatic monitoring stations report surface \chl{} roughly every
      four hours. The benchmark uses station identifiers, observation times (Beijing), \chl{}
      in mg\,L$^{-1}$ ($\times1000$ to mg\,m$^{-3}$), turbidity and grid locations. The analyser
      supplier is a project partner. The monitoring agency reports monthly comparisons with
      manual samples; paired records were unavailable to quantify station measurement
      uncertainty. Stations sample a shallow surface layer, while the satellite integrates over
      an optical depth.
\item \textbf{GOCI.} Geostationary Ocean Color Imager on GK2B (GEO-KOMPSAT-2B), the operational Level-2
      \chl{} product (\texttt{chl}, mg\,L$^{-1}$; \texttt{flag}, validity) at $\sim$250\,m native
      resolution. From geostationary orbit it images each lake up to $\sim$8 times per
      daylight day (Beijing slots $\ldots$081530\,$\ldots$151530), which enables the same-sensor
      ceiling of Section~\ref{par:ceiling}. Delivered on a per-lake raster grid. We use the
      product as issued, applying no retuning.
\item \textbf{Sentinel-3.} OLCI (Ocean and Land Colour Instrument) aboard Sentinel-3A/B, the Level-2
      Water Full Resolution neural-net \chl{} product (\texttt{CHL\_NN}, mg\,m$^{-3}$) at $\sim$300\,m,
      with its error estimate \texttt{chl\_err}, the \texttt{wqsf} quality flags, and an observation
      mask, nearest-neighbour mapped to the same fixed per-lake grid as GOCI. Polar-orbiting, $\sim$1
      pass/day, cloud-gapped, available for all three lakes. It uses different optics and retrieval
      processing from GOCI. Sentinel-3 is withheld in C2 and is an input in C3 and C4. The two products
      have different native resolutions and nearest-neighbour regridding does not match their
      response functions, which may contribute to measured disagreement.
\item \textbf{Boundaries.} Provincial shapefiles define each lake mask and grid geometry.
\end{itemize}

\paragraph{Timezones and the UTC shift.}
GOCI \texttt{scene\_time\_beijing} and in-situ \texttt{station\_time} are Beijing time. Sentinel-3
\texttt{time\_start\_utc} is UTC and is shifted by $+8$\,h to Beijing before any match-up
(\texttt{scripts/cache\_olci.py}, \texttt{scripts/matchup\_bw.py}). Sentinel-3, being a daily field, is
indexed by the Beijing \emph{date} of the pass.

\paragraph{Benchmark window.}
The window runs 2021--2024.

\paragraph{Preprocessing and cleaning.}
In-situ rows flagged as maintenance have their water-quality fields set to missing and are dropped.
Duplicates are collapsed by median. Each station is mapped to its nearest in-lake grid pixel
(\texttt{grid\_row}, \texttt{grid\_col}). For Chao and Hongze, the index builder
(\texttt{scripts/build\_lake\_alignment.py}) selects each station's nearest reading to each GOCI
scene. Table~\ref{tab:datasheet_full} summarises the archived records used in the benchmark.
Objectives with temporal weighting use the weights stored in the corresponding index.
GOCI cache pixels store $\log1p(\chl)$ with a validity mask. The Sentinel-3 cache stores raw
mg\,m$^{-3}$ with a validity mask.

\paragraph{Scene-level satellite normalization.}
To reduce sensitivity to differences in the retrieval level, each satellite field is normalized
per scene using valid-pixel statistics (Appendix~\ref{app:matchup}). For GOCI (\texttt{\_apply\_goci\_norm}), with $\text{valid}=\{\text{mask}>0\}$, the cached log1p
value is first mapped back to linear, $\chl=\operatorname{expm1}(\log1p\_\chl)$, then normalized,
\begin{equation}
g\_\text{norm} =
\begin{cases}
\dfrac{\chl-\mu}{\max(\sigma,\,0.1)}, & \text{valid},\\[4pt]
0, & \text{else}
\end{cases}
\end{equation}
where $\mu,\sigma$ are the mean and std of $\chl$ over valid pixels of that scene. For Sentinel-3
(\texttt{\_apply\_olci\_norm}) the cache already stores raw \chl{}, so the same
$(\chl-\mu)/\max(\sigma,0.1)$ map is applied directly to the raw pixels. The transform is
direction-preserving on the valid support, using the positive divisor $\max(\sigma,0.1)$.
An entirely masked retrieval supplies zero satellite values and an empty mask.

\paragraph{Boundaries and distribution.}
Per-lake geolocation (\texttt{lat}, \texttt{lon}, \texttt{lake\_mask}) is stored in
\texttt{lake\_meta\_taihu.npz}. Provincial shapefiles define lake extent. The benchmark uses
environmental observations. Processing and evaluation entry points are listed in
Table~\ref{tab:repro}. The authors maintain the BloomField benchmark archive. The linked Hugging
Face data card describes access and reuse terms by asset. The satellite products are available from
their original providers.

\section{Input Configurations and Channel Assembly}
\label{app:configs}

The four configurations add sources in turn. Table~\ref{tab:channels} describes the shared raster
assembler (\texttt{dataset/scene.py}); model-specific runners adapt the inputs as documented in
Appendix~\ref{app:models}. The
unified look-back window is $W=12$. The static block is (lat, lon, lake-mask) min--max normalized and
zero-padded to $(H_\text{PAD},W_\text{PAD})$, each a multiple of 32 for the ResNet/U-Net encoders,
and cropped back to the lake grid at the output. The time block is
$(\sin\text{doy},\cos\text{doy},\sin\text{hr},\cos\text{hr})$ with periods 365 and 24. The station
block is a sparse channel pair (log1p value, mask) written only at context-station pixels under
strict leave-target-out. The target station's own value is never present.

\begin{table*}[t]
\centering\small
\setlength{\tabcolsep}{5pt}
\begin{tabular}{@{}clp{9.6cm}c@{}}
\toprule
Config & Sources & Channel list (in order) & \# ch \\
\midrule
C1 & stations & station\_chl, station\_mask, lat, lon, lake\_mask, $\sin$doy, $\cos$doy, $\sin$hr, $\cos$hr & 9 \\
\addlinespace
C2 & +\,GOCI (single sat.) & goci\_norm, goci\_mask, [lat, lon, lake\_mask], [$\sin$doy, $\cos$doy, $\sin$hr, $\cos$hr], station\_chl, station\_mask & 11 \\
\addlinespace
C3 & +\,Sentinel-3 (two sats.) & C2 $\cup$ \{olci\_norm, olci\_mask\} & 13 \\
\addlinespace
C4 & +\,temporal & C3 $\cup$ $W\!\times$\{prior goci\_norm, mask\} $\cup$ $W\!\times$\{prior neighbour-station lag value, mask\} & $13+4W=61$ \\
\bottomrule
\end{tabular}
\normalsize\caption{Channel assembly per configuration ($W=12$). In C2--C4 the current GOCI value/mask occupy
channels 0--1, the static block channels 2--4, the time block channels 5--8, and the sparse station
block channels 9--10. C3/C4 add Sentinel-3 at channels 11--12. C4 then stacks $W$ prior GOCI frames
(2\,ch each, channels 13--36) and $W$ prior neighbour-station lag frames (2\,ch each, channels
37--60). No target self-history is ever included. C1 uses a distinct compact layout with the sparse
station pair first. The counts refer to the shared raster assembler.}
\label{tab:channels}
\end{table*}

\paragraph{Scientific readouts.}
C1--C4 comparisons use separately trained configurations. C2 adds GOCI and withholds Sentinel-3
from both input and loss. C3 supplies both products and measures output consistency with its
satellite inputs. C4 adds prior GOCI frames and neighbour-station history together. The target's
own history is withheld.

\section{Training Details}
\label{app:training}

\paragraph{Optimizer and training budget.}
The raster training recipe uses AdamW with base learning rate $10^{-3}$, weight decay $10^{-4}$,
cosine annealing, and gradient clipping at norm 1 where that recipe applies. The FNO spectral
convolution uses float32 internally. Optimisers, stopping rules, and epoch budgets are
runner-specific. For example, MMGN uses Adam, clips at norm 5 and retains the checkpoint with the
lowest finite training loss. The archived Chao and Hongze MMGN-C3 seed-1 runs reached 120 epochs.

\paragraph{Direct value loss.}
U-Net and FNO use a match-up-weighted station Huber loss with $\delta=1$ at the held-out target
pixel, in $\log1p(\chl)$ space,
\begin{equation}
L_\text{direct} = \operatorname{mean}_i\big[\,w_i\cdot \mathrm{Huber}_{\delta=1}(\hat y_i,\,y_i)\,\big]
\end{equation}
where $\hat y_i$ is the field read at the station pixel and $w_i$ is the stored temporal-alignment
weight (Appendix~\ref{app:data}). The original MMGN run computed its log-label scaling statistics
from the full loaded index, while its optimisation used training scenes.
Diffusion/generative models use their native training objective (self-supervised denoising / flow
matching / score matching) as documented per model in Appendix~\ref{app:models}.

\paragraph{Structure loss and optional gate.}
On the channel-concatenation image backbones (U-Net, FNO) at C2--C4, the value loss is augmented
with a scale-free \emph{gradient-direction} consistency loss weighted by $\lambda=0.5$:
$L = L_\text{direct} + \lambda\,L_\text{grad}$. The base per-sensor loss is a cosine gradient loss
computed with $3\times3$ Sobel operators over ``fully-valid interior'' pixels (all nine neighbours
of the sensor mask valid) where the sensor gradient is well-defined ($|\nabla\text{sat}|>0.05$):
\begin{equation}
L^{(k)}_\text{grad} = \frac{\sum_{p\in\Omega_k}\big(1-\cos(\nabla\hat y_p,\ \nabla s^{(k)}_p)\big)}
{\sum_{p\in\Omega_k}1}
\end{equation}
for satellite $k\in\{\text{GOCI},\text{Sentinel-3}\}$ with field $s^{(k)}$ and support $\Omega_k$. The
cosine form is level-invariant: it aligns field \emph{shape} toward the sensor without inflating
gradient magnitude, avoiding the unit mismatch of a raw-MSE gradient loss (pred is in $\log1p$ space,
the sensor in scene-$z$ space).

The implementation also defines the optional two-sensor gate below. This gate is inactive in the
reported runs:
\begin{equation}
L_\text{grad} = \operatorname{mean}_b\Big[\,w^{\text{goci}}_b\,L^{\text{goci}}_{\text{grad},b}
\;+\; w^{\text{olci}}_b\,L^{\text{olci}}_{\text{grad},b}\,\Big]
\end{equation}
with per-sensor gate $w^{(k)}_b = \max\!\big(0,\ r_{k,t(b)}\big)$, where $r_{k,t}$ is satellite
$k$'s per-scene station-agreement correlation (from
\texttt{outputs/scene\_rt.csv}). A sensor that disagrees with the stations in a scene gets gate $0$
for the gradient loss. This gate does not alter the input channels.

\paragraph{Ungated GOCI runs.}
The reported runs lacked \texttt{scene\_rt.csv}, so gating was disabled
(\texttt{return\_gate=False}) and the active gradient term used GOCI without scene weights.
The raster assembler retains Sentinel-3 value and mask channels in C3 and C4; C2 excludes them. The $\lambda=0$
setting turns off gradient supervision; Table~\ref{tab:lambda} reports the matched U-Net ablation.

\paragraph{Orchestration, GPU, and resume.}
Runs are dispatched by \texttt{scripts/run.py}, which schedules each model at its valid configs and
seeds across two NVIDIA H100 GPUs plus a small CPU pool. Light jobs are dispatched first. Each job is gated on its
own VRAM footprint (heavy diffusion UNets vs light field CNNs vs compact graph models) so a shared card
is packed without OOM. Per-job intra-op threads are capped to a fair share of the cores to avoid
oversubscription, and \texttt{PYTORCH\_CUDA\_ALLOC\_CONF} set to
\texttt{expandable\_segments:True} keeps reserved VRAM close to allocated. Completed jobs write a \texttt{.done} marker so a re-run resumes rather than
recomputes. Seeds are $\{1,2,3\}$ for stochastic models. Deterministic models run once.

\section{Model Roster and Architectures}
\label{app:models}

Table~\ref{tab:roster_full} lists every benchmarked method, its fusion group, the configurations it
is actually run at (per the run registry), whether it emits a whole-lake field or only station
points, its output type before the common conformal $\sigma$ wrap, and its artifacts. Where an
official implementation exists it is vendored unchanged and only the lake data pipeline is written.
Such cases are marked ``official.''

\begin{table*}[t]
\centering\small
\setlength{\tabcolsep}{5pt}
\begin{tabular}{@{}lllccl@{}}
\toprule
Method & Backbone & Configs & Field? & Output & Artifacts \\
\midrule
\multicolumn{6}{@{}l}{\textit{No fusion (single modality): the trusted stations only}}\\
DarkFarseer \citep{darkfarseer} & graph NN     & C1      & field & point          & preds, fields \\
IDW ($p{=}2$) / Ord.\ kriging    & classical    & C1      & field & point/$\sigma$  & preds, fields \\
Gaussian process                 & classical    & C1      & field & distribution   & preds ($\mu,\sigma$) \\
ImputeFormer \citep{imputeformer}& transformer  & C1      & point & point          & preds \\
Climatology / Persistence        & n/a          & C1 / -- & point & point          & preds \\
EnKF (DAPPER) \citep{evensen2003}& classical DA & C1      & point & ensemble       & preds \\
\addlinespace
\multicolumn{6}{@{}l}{\textit{Early (input-level) fusion: satellite appended as an input}}\\
IGNNK \citep{ignnk}             & graph NN         & C1--C3 & field & point & preds, fields \\
U-Net                           & CNN              & C1--C4 & field & point & preds, fields \\
FNO \citep{fno}                 & neural operator  & C1--C4 & field & point & preds, fields \\
Perceiver IO \citep{perceiverio}& transformer      & C1--C4 & field & point & preds, fields \\
MMGN \citep{mmgn}               & INR              & C1--C3 & field & point & preds, fields \\
\addlinespace
\multicolumn{6}{@{}l}{\textit{Intermediate (feature-level) fusion: two-branch feature fusion}}\\
GgNet \citep{ggnet}             & graph NN     & C1--C3 & field & point        & preds, fields \\
VN-Net \citep{vnnet}            & CNN + graph  & C2, C3 & field & point        & preds, fields \\
\addlinespace
\multicolumn{6}{@{}l}{\textit{Generative fusion: learn a field prior, condition on observations}}\\
DiffRecon \citep{diffrecon}     & diffusion    & C2, C3 & field & distribution & preds, fields \\
PriSTI \citep{pristi}           & diffusion    & C1--C3 & point & distribution & preds \\
SDA \citep{sda}       & diffusion    & C2, C3 & field & distribution & preds, fields \\
Flow-matching \citep{lipman2023}& flow         & C2, C3 & field & distribution & preds, fields \\
\bottomrule
\end{tabular}
\normalsize\caption{Method roster, grouped by how each fuses the two modalities (backbone is a separate attribute).
For the models spanning C1--C4, C1 is the no-satellite single-modality baseline and the satellite enters
at C2 and above (for IGNNK as node features, for the image backbones as a raster channel), so those
models straddle the no-fusion and early-fusion regimes across configs. ``Configs'' are the configurations
actually launched (U-Net/FNO additionally run a $\lambda{=}0$ gradient-loss ablation at C2, C3).
``Field?'' is whether a whole-lake field is produced; point-only imputers are excluded from the
field-structure axis. ``Output'' is point vs.\ distribution before the shared conformal $\sigma$.
Artifacts: station-level \texttt{preds\_*.csv} and, under \texttt{SCENE\_DUMP\_FIELDS=1}, reconstructed
fields on sampled test scenes.}
\label{tab:roster_full}
\end{table*}

\paragraph{Architecture notes (one line each, provenance in the code).}
\begin{itemize}[nosep,leftmargin=1.2em]
\item \textbf{IGNNK} \citep{ignnk}: official (Wu et al., AAAI'21): order-$K$ diffusion graph
      convolution (\texttt{D\_GCN}) with forward/backward random-walk matrices over a spatiotemporal
      window; self-supervised node masking; C1 station kriging with the held-out column masked over
      the whole window; field via Gaussian station$\to$pixel virtual query nodes. At the fusion configs
      the scene-normalized satellite is appended as extra node features, so station nodes \emph{and}
      virtual lake-pixel nodes carry GOCI (C2) and GOCI plus Sentinel-3 (C3) and the graph propagates
      satellite \emph{shape}, not its biased values, across the field (reported as \texttt{ignnk} at
      C2/C3); this is the standard node-feature augmentation of IGNNK, not a method proposed here.
\item \textbf{DarkFarseer} \citep{darkfarseer}: official (Liang et al., 2025): SeTS temporal
      enhancement, \texttt{SpatialConvOrderK} diffusion GCN, RSCL contrastive loss, and SDGS graph
      denoising over a sparse $k$-NN ($k{=}3$) station graph; neighbour temporal context but no
      target self-history (C1-style); field via the IGNNK virtual-node expansion.
\item \textbf{IDW / Ordinary kriging}: leave-target-out inverse-distance weighting (power
      $p{=}2$) and PyKrige ordinary kriging (linear variogram); C1; both emit a scalar prediction and
      a full field.
\item \textbf{Gaussian process}: sklearn GPR on (lat, lon) in $\log1p$ space with an
      RBF\,+\,WhiteKernel refit per scene (predictive std $\to$ distribution); the C3 variant is
      regression kriging (ordinary kriging on GPR residuals with GOCI-at-station as covariate).
\item \textbf{Climatology}: per-station training-set mean, falling back to the global mean;
      C1; point.
\item \textbf{Persistence}: most-recent station reading; a diagnostic temporal lower bound,
      not part of the field task (it produces no field).
\item \textbf{EnKF (DAPPER)} \citep{evensen2003}: official DAPPER \texttt{EnKF\_analysis} +
      \texttt{GaussRV}: per-station $\log1p(\chl)$ state, forecast is relaxed persistence toward a
      leave-one-out spatial climatology (never the target's own mean), analysis assimilates the other
      stations' readings indexed to that scene through a Gaussian(distance) background covariance; one filter per
      held-out station.
\item \textbf{ImputeFormer} \citep{imputeformer}: official (Nie et al., KDD'24): low-rankness
      induced spatiotemporal imputation transformer on the 9-station series ($x{=}(B,T,9,1)$),
      self-supervised target masking; station-only point predictor (no field).
\item \textbf{U-Net}: \texttt{segmentation\_models\_pytorch} ResNet-18 encoder (no pretraining),
      linear output predicting $\log1p(\chl)$; ingests the scene-normalized satellite as extra input
      channels; Huber value loss with optional ungated GOCI Sobel cosine loss (C2--C4).
\item \textbf{FNO} \citep{fno}: official \texttt{neuralop} Fourier Neural Operator (width 32,
      depth 4, $16\times16$ modes) as a channel-concatenation field backbone; same value + structure
      loss as U-Net.
\item \textbf{Perceiver IO} \citep{perceiverio}: official (lucidrains): $16\times16$ patchify of
      the padded input into 252 data tokens, cross-attended by normalized-(lat,lon) coordinate
      queries; Huber at station pixels; supports C1--C4.
\item \textbf{GgNet} \citep{ggnet}: official (De Felice et al., ICLR'24): nested
      location$\times$variable graph; the variable graph carries the GOCI-at-station covariate
      (C3), reducing to a location-graph kriging method when the covariate is uninformative
      (C1 = target variable only).
\item \textbf{VN-Net} \citep{vnnet}: official LGVNFM fusion module: a station-graph GCN branch
      whose node features cross-attend to a GOCI-image CNN feature map (plus a local image sample per
      station), with an IGNNK-style virtual-node head for the full field; C2/C3.
\item \textbf{MMGN} \citep{mmgn}: official Gabor implicit field backbone (Luo et al., ICLR'24)
      with per-scene latents and masked Huber training on standardised log station values.
      C2 appends local GOCI and C3 appends both local GOCI and Sentinel-3. Leave-one-out prediction
      fits a fresh scene latent using the remaining stations.
\item \textbf{DiffRecon}: official (Zhuang et al., CMAME'25): a DDPM over dense fields conditioned
      on a Voronoi interpolation of the sparse samples plus a mask channel, with inpainting-style hard
      replacement at observed pixels; the texture prior is trained self-supervised on the GOCI field
      ensemble and everything lives in a per-scene standardized space; C2/C3.
\item \textbf{PriSTI} \citep{pristi}: official (Liu et al., ICDE'23): conditional diffusion
      station$\times$time imputation with a graph-conv guide network; in C3 the guide coefficients are
      \gnorm{} sampled at the 9 station pixels over the window (native GOCI conditioning); strict LOO
      masks the target column; station-only distribution output.
\item \textbf{SDA} \citep{sda}: official (Rozet \& Louppe, NeurIPS'23): a VP-SDE score
      prior trained on affine pseudo-\chl{} fields $a\!\cdot\!g\_\text{norm}+b$, with GaussianScore
      posterior \emph{sampling} that assimilates the (LOO) station values as a Gaussian inverse
      problem; range-preserving, structured; C2/C3.
\item \textbf{Flow-matching}: pixel-space rectified flow from $x_0\!\sim\!\mathcal N(0,I)$ to
      $x_1{=}$GOCI field via a straight-line ODE, with a VelocityUNet (FiLM time + cross-attention
      station conditioning); MSE velocity loss plus a station anchor; Euler-ODE sampling; C2/C3.
\end{itemize}

\section{Metric Definitions and Evaluation Criteria}
\label{app:metrics}

Station value and station-contrast metrics use held-out observations in $\log1p(\chl)$ space.
Station predictions are clipped to $[0,229]$\,mg\,m$^{-3}$ before the log transform. For
probabilistic scoring write $y_i$ and $\mu_i$ for the observed and predicted log concentrations,
$z_i=(y_i-\mu_i)/\sigma_i$, and $e_i=\mathbb1\{y_i\ge\log1p(\theta)\}$. Here $\Phi$ and $\phi$ denote
the standard normal CDF and density.

\paragraph{Retrospective residual scale.}
For each model and lake, split the test rows at the median GOCI scene date. The scale for a block
is the residual standard deviation from the opposite block, with a pooled-test fallback if
fewer than $30$ residuals are available there and a floor of $10^{-6}$. Point and generative
predictors use the same procedure. This retrospective scale supports comparable station scores.

\paragraph{Ranking metrics.}
\begin{itemize}[nosep,leftmargin=1.2em]
\item \textbf{Value skill} (axis 1): $1-\mathrm{RMSE}/\mathrm{RMSE}_\text{clim}$, where the
      reference is the \emph{per-station} climatology fitted on the training window only and scored
      through the identical pipeline. Positive means the field outperforms knowing each station's own
      long-run mean; $0$ is that reference, not an assumed zero. We rank on RMSE skill rather than
      CRPS; their empirical rank agreement is reported below.
\item \textbf{Brier skill score} (axis 4, decision): with exceedance probability
      $p_i=1-\Phi\!\big((\log1p\,\theta-\mu_i)/\sigma_i\big)$ and Brier score
      $\mathrm{BS}=\tfrac1n\sum_i(p_i-e_i)^2$,
      \begin{equation}
      \mathrm{BSS}=1-\mathrm{BS}/\mathrm{BS}_\text{ref},
      \end{equation}
      where $\mathrm{BS}_\text{ref}$ uses the per-station bloom rate on the \emph{training} window.
      The reference must be out-of-sample for the same reason as axis 1: scoring against the
      per-station rate measured on the test labels is an in-sample oracle, and against it no method
      here shows positive skill.
\item \textbf{Relative economic value} (axis 4, operating characteristic): for a cost-loss ratio
      $C/L$, acting when $p_i\ge C/L$,
      \begin{equation}
      V=\frac{E_\text{clim}-E_\text{forecast}}{E_\text{clim}-E_\text{perfect}},\qquad
      E_\text{clim}=\min(C/L,\ \bar p),
      \end{equation}
      following \citet{murphy1977} and \citet{richardson2000}. The reference is the better of the
      two trivial policies, always act or never act, so $V>0$ means the forecast outperforms alerting on
      everything at that cost ratio. We report $V$ over the whole range of $C/L$ rather than fixing
      a single cost ratio, because the ratio is an operational quantity we are not in a position to
      set.
\item \textbf{MSDR} (calibration): mean standardized squared residual $\tfrac1n\sum_i z_i^2$; a
      calibrated $\sigma$ gives $1.0$, above $1$ is overconfident and below $1$ is timid. This
      replaces coverage (PICP), which is insensitive to how badly the tail is missed.
\end{itemize}

\paragraph{Station contrasts and concordance.}
\textbf{CCC} is Lin's concordance, with numerator $2\rho\sigma_{\hat y}\sigma_y$ and denominator
$\sigma_{\hat y}^2+\sigma_y^2+(\mu_{\hat y}-\mu_y)^2$.
\textbf{$r_\text{struct}$} is Pearson correlation of predicted and observed inter-station
differences after subtracting the corresponding per-station training climatology in log space,
pooled across scenes (Eq.~\ref{eq:rstruct}). There are at most $36$ station pairs per scene in
Tai or Chao and $15$ in Hongze. Table~\ref{tab:rstruct_ci} reports archived percentile ranges for this score.

\paragraph{Dense satellite-referenced structure ($r_\text{grad}$).}
Separately from the station axis, each field model's reconstructed field is scored against
\emph{both} satellites over the valid lake pixels: $r_\text{grad}^{(k)}$ is the Pearson correlation
of the Sobel-gradient magnitudes of the field and of sensor $k$ (GOCI, Sentinel-3), taken as the median
over scenes and mean over seeds. Differences from the model's C1 field show changes in agreement across configurations.
Sentinel-3 gives a withheld proxy in C2; a C3 score can reward agreement with a supplied input.
These dense comparisons quantify satellite proxy agreement. Station contrasts are evaluated
separately on the available stations.

\paragraph{Sweeps, bootstrap, and multi-seed averaging.}
The primary operating point is $\theta=12$\,mg\,m$^{-3}$, the lower of the two WHO action thresholds
\citep{chorus2021}, with $\theta=24$ reported alongside it. No cost ratio is
fixed: the decision axis is swept over $C/L\in[0.02,0.80]$ and reported as a curve. The archived Value
evaluator resamples scene blocks and defaults to $2000$ replicates. In its station-contrast branch,
repeated draws retain their original scene identifiers when station pairs are formed. We report the
archived station-contrast percentile ranges descriptively. Dense proxy intervals use the procedure
in Appendix~\ref{app:both_ci}. Station scores average predictions over available paired seeds, and
dense scores average seed-wise scene medians.

\begin{table}[t]
\centering\small
\setlength{\tabcolsep}{3pt}
\begin{tabular}{@{}p{2.2cm}p{2.0cm}p{2.7cm}@{}}
\toprule
Zero-skill reference & Expected & Measured (Tai/Chao/Hongze) \\
\midrule
LOO neighbour mean, raw & $-1$ & $-0.96/-1.00/-1.00$ \\
\quad same, anomaly & identity broken & $+0.24/-0.50/-0.51$ \\
Per-station climatology, raw & n/a & $+0.33/+0.38/+0.03$ \\
Mismatched-date sensor & $>0$ & $0.120/0.176/0.136$ \\
Constant scale & empirical rank check & Spearman $0.993$ \\
\bottomrule
\end{tabular}
\normalsize\caption{What each metric returns for references whose skill is zero by construction. A
constant-in-time field scores positively on the raw structure metric, and the smoothest interpolator
attains its theoretical floor of $-1$; neither is a statement about skill. Structure is therefore
compared within a lake, against that lake's measured null, and never across lakes on raw values. The mismatched-date sensor row is the permutation floor, a sensor field paired to the wrong scene; the constant-scale row gives the observed rank correlation for the two scores.}
\label{tab:nulls}
\end{table}

\paragraph{Empirical comparison of CRPS and RMSE ranks.}
For a fixed positive $\sigma$, Gaussian CRPS increases with the absolute error of an individual
prediction. Aggregate CRPS and RMSE can order models differently. Across $137$ model--lake
rows, their observed Spearman correlation was $0.993$, and the CRPS-to-RMSE ratio was
$0.557\pm0.019$. Four conditional-scale variants retained high rank correlations (minimum
$0.966$) and did not improve station calibration over the constant-scale procedure.

\paragraph{Why the target station's own history is masked.}
No model in any configuration uses the target station's own past values. A station's \chl{} is
strongly autocorrelated in time, so predicting its current value from its most recent reading is
nearly exact, reaching a concordance above $0.9$ and far exceeding any spatial reconstructor. Such a
predictor produces no field, however, and says nothing about \chl{} across the ungauged majority of
the lake, which is the difficulty of the task. Masking each target's history makes leave-one-out at a
station a faithful proxy for reconstruction at an unobserved location, and isolates
field-reconstruction skill from temporal imputation.

\paragraph{Cross-sensor comparison and triple collocation.}
Triple collocation requires uncorrelated source errors \citep{gruber2016}. The two operational
products can share retrieval or atmospheric-correction errors in turbid water
\citep{doerffer2007,ryu2012}. We compare their gradient agreement relative to a measured
permutation floor. This comparison estimates neither an error budget nor between-station
concentration accuracy.

\section{Full Per-Lake Results}
\label{app:results}
Tables~\ref{tab:full_tai}, \ref{tab:full_chao}, and~\ref{tab:full_hongze} give the complete
per-lake leaderboards, diffusion and non-diffusion ranked \emph{together} by station value skill.
Seed budgets differ by model and by lake and are given per row rather than assumed uniform.

Table~\ref{tab:capability} distils the leaderboards into the per-lake leader on each ranking axis.

\begin{table}[t]
\centering\small
\setlength{\tabcolsep}{2pt}
\begin{tabular}{@{}llll@{}}
\toprule
Lake & Value & Truth & Corrob. \\
\midrule
Tai    & ignnk C1 $.250$         & darkfarseer C1 $.602$   & mmgn C3 $.089$ \\
Chao   & unet C3$^{\ast}$ $.191$ & unet C3$^{\ast}$ $.286$ & ignnk C3 $.234$ \\
Hongze & perceiver C4 $.077$     & perceiver C1 $.219$     & ignnk C3 $.286$ \\
\bottomrule
\end{tabular}
\normalsize\caption{Per-lake leader on each ranking axis. \emph{Value} is skill over per-station
training climatology (reference RMSE $0.869$, $0.837$, $0.871$). \emph{Truth} is the anomaly
correlation over held-out station contrasts. \emph{Corrob.} is
the minimum over the two satellites of gradient agreement net of each sensor's floor. The value
leader is never the corroborated-structure leader. $^{\ast}$\,marks the $\lambda{=}0$ ablation, and
\texttt{ignnk}\,C1 is close to the Lake Tai station-contrast leader, at $.601$. Entries are point estimates. Table~\ref{tab:rstruct_ci} gives descriptive station-contrast ranges, and Table~\ref{tab:both_ci} gives dual-satellite score intervals. Exceedance BSS and GOCI-alone agreement are reported separately.}
\label{tab:capability}
\end{table}

\paragraph{Seed stability.}
To expose run-to-run stability we score each seed on its own and report the across-seed spread over
the $113$ multi-seed (lake, model) groups. The median across-seed standard deviation of value skill is
$0.026$ for the non-diffusion methods and $0.082$ for the diffusion methods, where \texttt{sda} and
\texttt{fm} reach $1.1$ and $0.34$; their placements, and any row with fewer than three seeds
($n_s{<}3$, flagged per row), are indicative only, not method-level results. The leaderboards score the
\emph{seed-averaged prediction}, so for such high-variance models a tabulated skill can differ from the
mean of the per-seed skills (e.g.\ \texttt{sda} on Lake Tai scores $-1.15$ on the seed mean against a
$-0.76$ mean of per-seed skills). Because the scene-bootstrap interval on the seed mean does not
propagate this variance, we treat differences smaller than a model's own seed spread as unresolved: the
value leaders lead their runners-up by $0.034$, $0.004$ and $0.008$ while carrying seed standard
deviations of $0.034$, $0.005$ and $0.008$, so the top row is within seed noise in every lake.

\paragraph{GOCI availability on the paired test records.}
For the IGNNK C2--C1 comparison, the two configurations share held-out scene--station keys
within each lake. We average predictions over three seeds and classify GOCI availability by the
valid lake-pixel count in the current scene (zero versus at least one). Empty/present groups
contain $3216/3183$ records on Tai, $5672/4920$ on Chao, and $4266/3678$ on Hongze. The
paired changes in Value are $-0.065/-0.061$, $-0.003/-0.007$ and $+0.043/+0.034$,
respectively. The Chao empty-group interval includes zero. These are configuration contrasts
on common records; the two configurations were trained separately.

\paragraph{Generative models: axis by axis.}
Because the diffusion and flow models are ranked \emph{together} with every other method in the
leaderboards above, the comparison is direct, not a separate table. Diffusion leads no axis in any
lake, and the axis-by-axis pattern is worth stating. The best diffusion result on value is \texttt{pristi},
fifth of $39$ methods on Lake Tai ($+0.159$) and sixteenth on Lake Chao ($+0.111$); but \texttt{pristi}
is a station-series imputer that emits no field, so it cannot supply the deliverable and is scored
only on metrics defined at stations. Among the models that do emit a field, \texttt{diffrecon} clears the
per-station climatology only marginally and only on the two easier lakes ($+0.055$/$+0.100$),
\texttt{sda}'s best configuration is below the climatology on two of the three lakes (positive only on
Lake~Chao, $+0.03$), and \texttt{fm} is negative on all three lakes by a large margin ($-0.62$ to $-1.60$);
\texttt{diffrecon} and \texttt{sda} have small dense proxy scores, staying within
$\pm0.03$ of their permutation floors in every lake.

One model departs from this pattern. \texttt{fm} recovers $0.56$--$0.69$ of the GOCI gradient field above
the permutation floor on five of its six configurations (dropping to $0.17$ on Lake~Hongze at C3),
placing it among the strongest methods on the sensor-structure axis, while simultaneously posting the
worst station values in the benchmark and an overconfident $\sigma$ (MSDR $4.19$ at C2 on Lake Tai,
against $1.0$ for a calibrated scale). This high GOCI agreement coexists with negative station
Value. Flow matching at C3 on Chao is a positive dual-sensor exception ($S_\text{both}=0.0495$,
$95\%$ interval $[0.0346,0.0654]$). The separated axes make the trade-off visible.

\paragraph{Tai generative-model diagnostics.}
On a fixed $150$-scene sample from Tai, a C2 flow-matching checkpoint with $20$ Euler steps
had sampling variance near $3.1\%$ of its single-sample MSE. Shuffling station conditioning
changed predictions far less than swapping the GOCI input in that diagnostic. On a separate
$60$-scene sample, some SDA corrector configurations diverged, and paired DiffRecon RMSE
intervals for removing Voronoi conditioning included zero. These archived diagnostics apply
to the checked checkpoints and interventions.

Reading the columns: \emph{Value} and \emph{BSS} are skill scores, so $0$ is the out-of-sample
per-station reference rather than an arbitrary origin; $r_\text{str}$ is truth-anchored structure;
GOCI and Sen-3 are dense gradient agreement net of each sensor's permutation floor; MSDR is the
$\sigma$ calibration check. Station-contrast scores are read against each lake's empirical null.
Rankings use the point estimates of Value, $r_\text{struct}$, and the corroborated axis. BSS and MSDR
are reported as diagnostics. Resampling summaries are descriptive and have no family-wise adjustment.

\paragraph{Confidence intervals on the corroborated-structure axis.}
The leaderboards report the corroborated-structure score \emph{Both}, the per-sensor Sobel-gradient agreement net of each sensor's permutation floor minimised over the two satellites, as a point estimate. Its uncertainty uses $2000$ scene-block bootstrap replicates, with the minimum taken inside each replicate at fixed per-sensor permutation floors. For the two per-location leaders at C3,
\begin{center}
\small
\begin{tabular}{@{}lcc@{}}
\toprule
\emph{Both} (C3) & \texttt{ignnk} & \texttt{mmgn} \\
\midrule
Lake Tai & $+0.054$\,[$+.03,+.08$] & $+0.089$\,[$+.05,+.14$] \\
Lake Chao & $+0.234$\,[$+.20,+.27$] & $+0.041$\,[$-.01,+.08$] \\
Lake Hongze & $+0.286$\,[$+.27,+.33$] & $+0.107$\,[$+.08,+.13$] \\
\bottomrule
\end{tabular}
\end{center}
\texttt{ignnk} clears its floor on all three lakes, and the deliverable base \texttt{mmgn} clears it on Lake Tai and Lake Hongze; on Lake Chao the \texttt{mmgn} interval $[-.01,+.08]$ includes zero, so its weakest corroborated case is not distinguishable from chance. Corroborated structure is thus resolved above the permutation floor for per-location fusion on five of the six model--lake cells. The same intervals for every field model are in Table~\ref{tab:both_ci}.

\begin{table*}[t]
\centering\small\setlength{\tabcolsep}{5pt}
\begin{tabular}{@{}llccccccccc@{}}
\toprule
Model & Config & $n_s$ & Value & 95\% CI & BSS & $r_\text{str}$ & Both & GOCI & Sen-3 & MSDR \\
\midrule
\texttt{ignnk} & C1 & 3 & 0.250 & [0.23, 0.27] & 0.327 & 0.60 & $-$0.01 & $-$0.00 & $-$0.01 & 1.14 \\
\texttt{darkfarseer} & C1 & 3 & 0.216 & [0.20, 0.23] & 0.296 & 0.60 & $-$0.01 & $-$0.01 & 0.01 & 1.13 \\
\texttt{ignnk} & C3 & 3 & 0.192 & [0.17, 0.21] & 0.230 & 0.54 & 0.05 & 0.33 & 0.05 & 1.10 \\
\texttt{ignnk} & C2 & 3 & 0.187 & [0.16, 0.21] & 0.173 & 0.51 & $-$0.01 & 0.53 & $-$0.01 & 1.04 \\
\texttt{pristi} & C1 & 3$^{d}$ & 0.159 & [0.14, 0.18] & 0.217 & 0.45 & -- & -- & -- & 1.03 \\
\texttt{mmgn} & C2 & 3 & 0.141 & [0.12, 0.16] & 0.056 & 0.22 & $-$0.02 & 0.34 & $-$0.02 & 1.05 \\
\texttt{imputeformer} & C1 & 3 & 0.141 & [0.13, 0.16] & 0.182 & 0.45 & -- & -- & -- & 1.08 \\
EnKF-DA & C1 & det & 0.133 & [0.12, 0.15] & 0.046 & 0.47 & -- & -- & -- & 1.20 \\
\texttt{mmgn} & C1 & 3 & 0.131 & [0.11, 0.15] & 0.042 & 0.15 & 0.00 & 0.00 & 0.00 & 1.06 \\
\texttt{vnnet} & C2 & 3 & 0.115 & [0.09, 0.14] & 0.006 & 0.56 & $-$0.03 & 0.11 & $-$0.03 & 1.11 \\
\texttt{mmgn} & C3 & 3 & 0.111 & [0.09, 0.13] & 0.009 & 0.11 & 0.09 & 0.33 & 0.09 & 1.09 \\
\texttt{unet} & C3$^{\ast}$ & 3 & 0.101 & [0.08, 0.12] & $-$0.003 & 0.05 & 0.03 & 0.03 & 0.07 & 1.11 \\
\texttt{unet} & C2 & 3 & 0.086 & [0.06, 0.11] & 0.025 & 0.16 & $-$0.01 & 0.74 & $-$0.01 & 1.07 \\
\texttt{vnnet} & C3 & 3 & 0.084 & [0.06, 0.11] & $-$0.031 & 0.43 & 0.03 & 0.08 & 0.03 & 1.11 \\
\texttt{perceiver} & C3 & 3 & 0.081 & [0.06, 0.10] & $-$0.095 & 0.07 & $-$0.03 & 0.00 & $-$0.03 & 1.19 \\
\texttt{unet} & C2$^{\ast}$ & 3 & 0.065 & [0.04, 0.09] & $-$0.053 & 0.01 & $-$0.02 & 0.07 & $-$0.02 & 1.16 \\
\texttt{diffrecon} & C2 & 3$^{d}$ & 0.055 & [0.04, 0.07] & 0.090 & 0.24 & $-$0.01 & $-$0.01 & 0.01 & 1.03 \\
\texttt{diffrecon} & C3 & 3$^{d}$ & 0.053 & [0.03, 0.07] & 0.097 & 0.23 & 0.01 & 0.01 & 0.03 & 1.07 \\
\texttt{unet} & C1 & 3 & 0.032 & [0.01, 0.06] & $-$0.108 & $-$0.07 & $-$0.02 & $-$0.01 & $-$0.02 & 1.24 \\
\texttt{perceiver} & C2 & 3 & 0.029 & [0.01, 0.05] & $-$0.123 & 0.07 & $-$0.02 & 0.00 & $-$0.02 & 1.23 \\
\texttt{ggnet} & C1 & 3 & 0.024 & [0.00, 0.05] & $-$0.163 & $-$0.23 & $-$0.03 & $-$0.00 & $-$0.03 & 1.41 \\
\texttt{perceiver} & C1 & 3 & 0.013 & [$-$0.01, 0.03] & $-$0.240 & $-$0.19 & $-$0.03 & $-$0.00 & $-$0.03 & 1.32 \\
\texttt{ggnet} & C2 & 3 & 0.006 & [$-$0.02, 0.03] & $-$0.217 & $-$0.32 & $-$0.02 & $-$0.01 & $-$0.02 & 1.42 \\
\texttt{ggnet} & C3 & 3 & $-$0.001 & [$-$0.02, 0.02] & $-$0.231 & $-$0.36 & $-$0.02 & $-$0.01 & $-$0.02 & 1.42 \\
\texttt{fno} & C4 & 3 & $-$0.005 & [$-$0.03, 0.02] & $-$0.143 & $-$0.02 & 0.00 & 0.70 & 0.00 & 1.16 \\
\texttt{unet} & C3 & 3 & $-$0.011 & [$-$0.03, 0.01] & $-$0.188 & 0.03 & 0.00 & 0.72 & 0.00 & 1.22 \\
\texttt{fno} & C3 & 3 & $-$0.011 & [$-$0.04, 0.01] & $-$0.147 & $-$0.07 & 0.01 & 0.70 & 0.01 & 1.23 \\
\texttt{fno} & C2 & 3 & $-$0.011 & [$-$0.04, 0.01] & $-$0.160 & $-$0.02 & $-$0.01 & 0.74 & $-$0.01 & 1.22 \\
\texttt{sda} & C3 & 3$^{d}$ & $-$0.012 & [$-$0.04, 0.01] & 0.084 & 0.14 & 0.00 & 0.00 & 0.00 & 1.10 \\
\texttt{unet} & C4 & 3 & $-$0.026 & [$-$0.05, $-$0.00] & $-$0.172 & 0.06 & $-$0.00 & 0.71 & $-$0.00 & 1.20 \\
\texttt{fno} & C1 & 3 & $-$0.027 & [$-$0.05, $-$0.00] & $-$0.184 & $-$0.17 & $-$0.00 & $-$0.00 & $-$0.00 & 1.27 \\
\texttt{perceiver} & C4 & 3 & $-$0.028 & [$-$0.05, $-$0.01] & $-$0.263 & $-$0.16 & $-$0.01 & $-$0.00 & $-$0.01 & 1.28 \\
\texttt{fno} & C3$^{\ast}$ & 3 & $-$0.074 & [$-$0.10, $-$0.05] & $-$0.221 & $-$0.09 & 0.00 & 0.01 & 0.00 & 1.20 \\
\texttt{fno} & C2$^{\ast}$ & 3 & $-$0.089 & [$-$0.11, $-$0.07] & $-$0.262 & $-$0.17 & $-$0.01 & 0.11 & $-$0.01 & 1.27 \\
\texttt{pristi} & C2 & 3$^{d}$ & $-$0.153 & [$-$0.18, $-$0.13] & $-$0.326 & $-$0.38 & -- & -- & -- & 1.31 \\
\texttt{pristi} & C3 & 3$^{d}$ & $-$0.174 & [$-$0.20, $-$0.15] & $-$0.350 & $-$0.30 & -- & -- & -- & 1.24 \\
\texttt{fm} & C3 & 3$^{d}$ & $-$0.729 & [$-$0.76, $-$0.70] & 0.102 & 0.32 & 0.01 & 0.61 & 0.01 & 2.30 \\
\texttt{fm} & C2 & 3$^{d}$ & $-$0.986 & [$-$1.01, $-$0.96] & 0.084 & 0.31 & $-$0.00 & 0.61 & $-$0.00 & 4.19 \\
\texttt{sda} & C2 & 3$^{d}$ & $-$1.150 & [$-$1.18, $-$1.12] & $-$1.146 & 0.23 & $-$0.01 & $-$0.01 & 0.02 & 2.19 \\
\midrule
GP neighbour smoother & C1 & det & 0.047 & [0.03, 0.06] & 0.099 & 0.24 & $-$0.01 & $-$0.01 & 0.00 & 1.03 \\
per-station climatology & -- & det & 0.000 & [$-$0.02, 0.02] & $-$0.331 & -- & -- & -- & -- & 1.54 \\
ordinary kriging & -- & det & $-$0.005 & [$-$0.03, 0.02] & $-$0.043 & 0.20 & $-$0.02 & $-$0.02 & 0.01 & 1.08 \\
inverse-distance weighting & -- & det & $-$0.043 & [$-$0.07, $-$0.02] & $-$0.116 & 0.22 & $-$0.01 & 0.02 & $-$0.01 & 1.17 \\
\bottomrule
\end{tabular}
\normalsize\caption{Full Lake Tai leaderboard, all methods ranked together by station value skill $1-\mathrm{RMSE}/\mathrm{RMSE}_\mathrm{clim}$ (reference RMSE $0.869$, fitted on the training window only). \emph{Config} is the input configuration C1--C4; $^{\ast}$ marks the $\lambda{=}0$ gradient-structure-loss ablation, which exists only for \texttt{unet} and \texttt{fno} because those are the only backbones that implement the loss. $n_s$ is the number of seeds averaged before scoring; \emph{det} = deterministic single run; $^{d}$ marks the 9 diffusion models, whose seed budgets differ by lake and are given per row rather than assumed. \emph{Value} and \emph{BSS} are skill scores against the per-station training climatology and training base rate (reference Brier $0.205$); positive means better than that reference. $r_\text{str}$ is the anomaly-corrected structure correlation across held-out stations, certified only at or above the $12.6$\,km median station spacing. \emph{Both} is the ranked sensor-structure axis: the minimum, over the two satellites, of gradient agreement net of that sensor's own permutation floor, so it credits only structure both sensors corroborate. GOCI and Sen-3 give the same quantity per sensor and are diagnostics, not ranks: a large GOCI value beside a null Sen-3 value is the single-reference over-fitting of Section~\ref{sec:lambda}. Point-only predictors emit no field and show ``--''. MSDR is the mean standardized squared residual ($1.0$ = calibrated $\sigma$). The four blocks below the rule are the degenerate zero-skill references.}
\label{tab:full_tai}
\end{table*}

\begin{table*}[t]
\centering\small\setlength{\tabcolsep}{5pt}
\begin{tabular}{@{}llccccccccc@{}}
\toprule
Model & Config & $n_s$ & Value & 95\% CI & BSS & $r_\text{str}$ & Both & GOCI & Sen-3 & MSDR \\
\midrule
\texttt{unet} & C3$^{\ast}$ & 3 & 0.191 & [0.17, 0.21] & 0.104 & 0.29 & $-$0.01 & 0.01 & $-$0.01 & 1.07 \\
\texttt{unet} & C1 & 3 & 0.187 & [0.17, 0.20] & 0.125 & 0.27 & $-$0.04 & $-$0.04 & 0.03 & 1.07 \\
\texttt{unet} & C2$^{\ast}$ & 3 & 0.180 & [0.16, 0.20] & 0.111 & 0.24 & 0.01 & 0.01 & 0.02 & 1.11 \\
\texttt{ggnet} & C3 & 3 & 0.176 & [0.16, 0.20] & 0.120 & 0.13 & $-$0.02 & 0.00 & $-$0.02 & 1.15 \\
\texttt{perceiver} & C1 & 3 & 0.169 & [0.15, 0.19] & 0.097 & 0.24 & $-$0.01 & $-$0.01 & $-$0.01 & 1.05 \\
\texttt{fno} & C2$^{\ast}$ & 3 & 0.166 & [0.15, 0.18] & 0.041 & 0.24 & 0.00 & 0.01 & 0.00 & 1.18 \\
\texttt{ggnet} & C2 & 3 & 0.165 & [0.15, 0.18] & 0.064 & 0.12 & $-$0.02 & $-$0.00 & $-$0.02 & 1.17 \\
\texttt{ggnet} & C1 & 3 & 0.162 & [0.14, 0.18] & 0.094 & 0.11 & $-$0.01 & $-$0.00 & $-$0.01 & 1.17 \\
\texttt{fno} & C1 & 3 & 0.159 & [0.14, 0.18] & 0.093 & 0.22 & $-$0.01 & $-$0.00 & $-$0.01 & 1.17 \\
\texttt{perceiver} & C2 & 3 & 0.148 & [0.13, 0.17] & 0.044 & 0.12 & $-$0.00 & $-$0.00 & 0.00 & 1.07 \\
\texttt{perceiver} & C3 & 3 & 0.143 & [0.12, 0.16] & 0.053 & 0.10 & $-$0.01 & 0.01 & $-$0.01 & 1.05 \\
\texttt{fno} & C3$^{\ast}$ & 3 & 0.141 & [0.12, 0.16] & 0.032 & 0.19 & 0.01 & 0.01 & 0.02 & 1.07 \\
\texttt{darkfarseer} & C1 & 3 & 0.140 & [0.12, 0.16] & 0.069 & $-$0.04 & $-$0.02 & 0.00 & $-$0.02 & 1.06 \\
\texttt{unet} & C4 & 3 & 0.122 & [0.10, 0.14] & 0.059 & 0.10 & $-$0.07 & 0.97 & $-$0.07 & 1.04 \\
\texttt{perceiver} & C4 & 3 & 0.121 & [0.10, 0.14] & 0.012 & $-$0.03 & $-$0.02 & $-$0.02 & 0.01 & 1.04 \\
\texttt{pristi} & C3 & 3$^{d}$ & 0.111 & [0.09, 0.13] & $-$0.027 & 0.16 & -- & -- & -- & 1.07 \\
\texttt{imputeformer} & C1 & 3 & 0.109 & [0.09, 0.13] & $-$0.020 & $-$0.11 & -- & -- & -- & 1.03 \\
\texttt{vnnet} & C2 & 3 & 0.106 & [0.08, 0.12] & $-$0.020 & $-$0.15 & $-$0.03 & $-$0.01 & $-$0.03 & 1.02 \\
\texttt{unet} & C3 & 3 & 0.104 & [0.08, 0.12] & 0.008 & 0.06 & $-$0.18 & 0.91 & $-$0.18 & 1.01 \\
\texttt{mmgn} & C2 & 3 & 0.104 & [0.08, 0.12] & $-$0.006 & 0.02 & $-$0.04 & 0.33 & $-$0.04 & 1.07 \\
\texttt{pristi} & C1 & 3$^{d}$ & 0.103 & [0.08, 0.12] & $-$0.033 & $-$0.09 & -- & -- & -- & 1.03 \\
\texttt{diffrecon} & C2 & 3$^{d}$ & 0.100 & [0.08, 0.12] & $-$0.032 & $-$0.07 & $-$0.00 & $-$0.00 & $-$0.00 & 1.06 \\
\texttt{vnnet} & C3 & 3 & 0.100 & [0.08, 0.12] & $-$0.029 & $-$0.17 & $-$0.04 & $-$0.04 & 0.00 & 1.03 \\
\texttt{mmgn} & C1 & 3 & 0.098 & [0.08, 0.12] & $-$0.013 & $-$0.04 & $-$0.01 & $-$0.00 & $-$0.01 & 1.05 \\
\texttt{fno} & C4 & 3 & 0.092 & [0.07, 0.11] & $-$0.067 & 0.14 & 0.02 & 0.86 & 0.02 & 1.06 \\
\texttt{diffrecon} & C3 & 3$^{d}$ & 0.090 & [0.07, 0.11] & $-$0.030 & $-$0.04 & $-$0.01 & $-$0.01 & 0.00 & 1.04 \\
\texttt{mmgn} & C3 & 3 & 0.086 & [0.07, 0.11] & $-$0.024 & $-$0.02 & 0.04 & 0.29 & 0.04 & 1.06 \\
\texttt{ignnk} & C1 & 3 & 0.084 & [0.06, 0.11] & $-$0.057 & $-$0.37 & $-$0.02 & $-$0.00 & $-$0.02 & 1.08 \\
\texttt{fno} & C3 & 3 & 0.081 & [0.06, 0.10] & $-$0.068 & 0.09 & $-$0.00 & 0.83 & $-$0.00 & 1.02 \\
\texttt{ignnk} & C2 & 3 & 0.079 & [0.06, 0.10] & $-$0.050 & $-$0.40 & $-$0.08 & 0.52 & $-$0.08 & 1.05 \\
\texttt{fno} & C2 & 3 & 0.078 & [0.06, 0.10] & $-$0.011 & 0.01 & $-$0.11 & 0.88 & $-$0.11 & 1.01 \\
EnKF-DA & C1 & det & 0.074 & [0.05, 0.09] & $-$0.051 & $-$0.26 & -- & -- & -- & 1.02 \\
\texttt{unet} & C2 & 3 & 0.070 & [0.05, 0.09] & $-$0.012 & $-$0.01 & $-$0.14 & 0.87 & $-$0.14 & 1.01 \\
\texttt{pristi} & C2 & 3$^{d}$ & 0.049 & [0.03, 0.07] & 0.008 & 0.07 & -- & -- & -- & 1.03 \\
\texttt{ignnk} & C3 & 3 & 0.042 & [0.02, 0.06] & $-$0.123 & $-$0.31 & 0.23 & 0.39 & 0.23 & 1.03 \\
\texttt{sda} & C2 & 3$^{d}$ & 0.029 & [0.00, 0.05] & $-$0.072 & $-$0.36 & $-$0.01 & 0.01 & $-$0.01 & 1.03 \\
\texttt{sda} & C3 & 3$^{d}$ & $-$0.396 & [$-$0.44, $-$0.36] & $-$0.602 & $-$0.35 & $-$0.00 & 0.01 & $-$0.00 & 1.38 \\
\texttt{fm} & C3 & 3$^{d}$ & $-$0.617 & [$-$0.65, $-$0.58] & $-$0.145 & $-$0.06 & 0.05 & 0.63 & 0.05 & 1.66 \\
\texttt{fm} & C2 & 3$^{d}$ & $-$0.811 & [$-$0.84, $-$0.79] & $-$0.198 & $-$0.09 & 0.00 & 0.69 & 0.00 & 2.79 \\
\midrule
GP neighbour smoother & C1 & det & 0.057 & [0.03, 0.08] & $-$0.075 & $-$0.47 & $-$0.02 & 0.00 & $-$0.02 & 1.03 \\
per-station climatology & -- & det & 0.000 & [$-$0.02, 0.02] & $-$0.414 & -- & -- & -- & -- & 1.41 \\
inverse-distance weighting & -- & det & $-$0.004 & [$-$0.03, 0.03] & $-$0.160 & $-$0.06 & $-$0.02 & $-$0.02 & 0.01 & 1.19 \\
ordinary kriging & -- & det & $-$0.083 & [$-$0.12, $-$0.05] & $-$0.234 & $-$0.22 & $-$0.00 & 0.00 & $-$0.00 & 1.19 \\
\bottomrule
\end{tabular}
\normalsize\caption{Full Lake Chao leaderboard, ranked and columned exactly as Table~\ref{tab:full_tai} (reference RMSE $0.837$, reference Brier $0.203$, median station spacing $7.8$\,km).}
\label{tab:full_chao}
\end{table*}

\begin{table*}[t]
\centering\small\setlength{\tabcolsep}{5pt}
\begin{tabular}{@{}llccccccccc@{}}
\toprule
Model & Config & $n_s$ & Value & 95\% CI & BSS & $r_\text{str}$ & Both & GOCI & Sen-3 & MSDR \\
\midrule
\texttt{perceiver} & C4 & 3 & 0.077 & [0.06, 0.10] & 0.201 & 0.20 & $-$0.00 & $-$0.00 & $-$0.00 & 1.00 \\
\texttt{perceiver} & C1 & 3 & 0.069 & [0.05, 0.09] & 0.179 & 0.22 & $-$0.01 & 0.01 & $-$0.01 & 1.04 \\
\texttt{perceiver} & C2 & 3 & 0.058 & [0.04, 0.08] & 0.173 & 0.20 & $-$0.00 & 0.00 & $-$0.00 & 1.09 \\
\texttt{unet} & C1 & 3 & 0.039 & [0.02, 0.06] & 0.120 & 0.07 & $-$0.00 & $-$0.00 & 0.01 & 1.12 \\
\texttt{unet} & C3$^{\ast}$ & 3 & 0.035 & [0.02, 0.05] & 0.131 & 0.16 & 0.01 & 0.01 & 0.03 & 1.08 \\
\texttt{perceiver} & C3 & 3 & 0.033 & [0.01, 0.05] & 0.147 & 0.20 & $-$0.01 & $-$0.01 & $-$0.00 & 1.07 \\
\texttt{fno} & C3$^{\ast}$ & 3 & 0.026 & [0.01, 0.04] & 0.133 & 0.04 & 0.01 & 0.01 & 0.04 & 1.03 \\
\texttt{fno} & C1 & 3 & 0.022 & [0.00, 0.04] & 0.122 & $-$0.09 & $-$0.01 & $-$0.01 & 0.00 & 1.10 \\
\texttt{unet} & C2$^{\ast}$ & 3 & 0.019 & [$-$0.00, 0.04] & 0.118 & 0.14 & 0.01 & 0.01 & 0.01 & 1.17 \\
\texttt{fno} & C2$^{\ast}$ & 3 & 0.019 & [$-$0.00, 0.04] & 0.121 & $-$0.12 & 0.01 & 0.01 & 0.01 & 1.09 \\
\texttt{unet} & C4 & 3 & 0.001 & [$-$0.02, 0.02] & 0.098 & 0.04 & $-$0.03 & 0.83 & $-$0.03 & 1.07 \\
\texttt{unet} & C2 & 3 & $-$0.020 & [$-$0.04, 0.00] & 0.092 & 0.09 & $-$0.06 & 0.80 & $-$0.06 & 1.11 \\
EnKF-DA & C1 & det & $-$0.022 & [$-$0.04, 0.00] & 0.099 & $-$0.26 & -- & -- & -- & 1.04 \\
\texttt{fno} & C4 & 3 & $-$0.024 & [$-$0.04, $-$0.00] & 0.080 & 0.02 & 0.20 & 0.52 & 0.20 & 1.02 \\
\texttt{unet} & C3 & 3 & $-$0.029 & [$-$0.05, $-$0.01] & 0.093 & 0.05 & $-$0.03 & 0.83 & $-$0.03 & 1.09 \\
\texttt{ignnk} & C2 & 3 & $-$0.037 & [$-$0.06, $-$0.02] & 0.061 & $-$0.55 & $-$0.04 & 0.39 & $-$0.04 & 1.00 \\
\texttt{vnnet} & C2 & 3 & $-$0.038 & [$-$0.06, $-$0.02] & 0.038 & $-$0.37 & $-$0.02 & 0.05 & $-$0.02 & 1.07 \\
\texttt{ignnk} & C3 & 3 & $-$0.045 & [$-$0.06, $-$0.03] & 0.058 & $-$0.50 & 0.29 & 0.37 & 0.29 & 1.02 \\
\texttt{vnnet} & C3 & 3 & $-$0.059 & [$-$0.08, $-$0.04] & 0.005 & $-$0.41 & 0.02 & 0.04 & 0.02 & 1.07 \\
\texttt{fno} & C3 & 3 & $-$0.060 & [$-$0.08, $-$0.04] & 0.067 & 0.01 & 0.11 & 0.71 & 0.11 & 1.06 \\
\texttt{sda} & C3 & 3$^{d}$ & $-$0.062 & [$-$0.08, $-$0.04] & 0.059 & $-$0.50 & 0.00 & 0.00 & 0.00 & 1.02 \\
\texttt{fno} & C2 & 3 & $-$0.066 & [$-$0.09, $-$0.05] & 0.049 & $-$0.05 & $-$0.00 & 0.40 & $-$0.00 & 1.13 \\
\texttt{diffrecon} & C2 & 3$^{d}$ & $-$0.071 & [$-$0.09, $-$0.05] & 0.056 & $-$0.38 & $-$0.01 & 0.01 & $-$0.01 & 1.03 \\
\texttt{ignnk} & C1 & 3 & $-$0.076 & [$-$0.09, $-$0.06] & 0.014 & $-$0.65 & $-$0.01 & 0.02 & $-$0.01 & 1.02 \\
\texttt{darkfarseer} & C1 & 3 & $-$0.080 & [$-$0.10, $-$0.06] & 0.018 & $-$0.70 & $-$0.00 & 0.00 & $-$0.00 & 1.04 \\
\texttt{mmgn} & C1 & 3 & $-$0.081 & [$-$0.10, $-$0.06] & 0.023 & $-$0.53 & $-$0.00 & $-$0.00 & 0.00 & 1.18 \\
\texttt{imputeformer} & C1 & 3 & $-$0.084 & [$-$0.10, $-$0.06] & 0.011 & 0.06 & -- & -- & -- & 1.28 \\
\texttt{mmgn} & C3 & 3 & $-$0.084 & [$-$0.10, $-$0.06] & 0.022 & $-$0.27 & 0.11 & 0.27 & 0.11 & 1.16 \\
\texttt{ggnet} & C1 & 3 & $-$0.090 & [$-$0.11, $-$0.07] & 0.013 & $-$0.56 & $-$0.00 & 0.01 & $-$0.00 & 1.04 \\
\texttt{mmgn} & C2 & 3 & $-$0.091 & [$-$0.11, $-$0.07] & 0.014 & $-$0.39 & $-$0.02 & 0.32 & $-$0.02 & 1.17 \\
\texttt{diffrecon} & C3 & 3$^{d}$ & $-$0.092 & [$-$0.12, $-$0.07] & 0.060 & $-$0.27 & $-$0.02 & $-$0.02 & 0.00 & 1.07 \\
\texttt{ggnet} & C3 & 3 & $-$0.101 & [$-$0.12, $-$0.08] & $-$0.006 & $-$0.55 & $-$0.00 & 0.01 & $-$0.00 & 1.04 \\
\texttt{pristi} & C1 & 3$^{d}$ & $-$0.102 & [$-$0.12, $-$0.08] & $-$0.011 & 0.08 & -- & -- & -- & 1.32 \\
\texttt{ggnet} & C2 & 3 & $-$0.104 & [$-$0.12, $-$0.08] & $-$0.004 & $-$0.56 & $-$0.00 & 0.01 & $-$0.00 & 1.05 \\
\texttt{pristi} & C3 & 3$^{d}$ & $-$0.116 & [$-$0.14, $-$0.10] & $-$0.029 & $-$0.02 & -- & -- & -- & 1.20 \\
\texttt{pristi} & C2 & 3$^{d}$ & $-$0.318 & [$-$0.34, $-$0.30] & $-$0.227 & 0.07 & -- & -- & -- & 1.73 \\
\texttt{sda} & C2 & 3$^{d}$ & $-$0.349 & [$-$0.38, $-$0.32] & $-$0.030 & $-$0.24 & 0.00 & 0.00 & 0.00 & 1.17 \\
\texttt{fm} & C3 & 3$^{d}$ & $-$0.728 & [$-$0.75, $-$0.70] & $-$0.104 & 0.20 & 0.00 & 0.17 & 0.00 & 1.06 \\
\texttt{fm} & C2 & 3$^{d}$ & $-$1.604 & [$-$1.63, $-$1.57] & $-$0.955 & 0.07 & $-$0.01 & 0.56 & $-$0.01 & 5.71 \\
\midrule
per-station climatology & -- & det & 0.000 & [$-$0.02, 0.02] & 0.094 & -- & -- & -- & -- & 1.10 \\
GP neighbour smoother & C1 & det & $-$0.053 & [$-$0.07, $-$0.03] & 0.062 & $-$0.57 & 0.00 & 0.02 & 0.00 & 1.03 \\
inverse-distance weighting & -- & det & $-$0.135 & [$-$0.16, $-$0.10] & 0.035 & $-$0.41 & 0.00 & 0.01 & 0.00 & 1.11 \\
ordinary kriging & -- & det & $-$0.140 & [$-$0.17, $-$0.11] & 0.038 & $-$0.56 & $-$0.00 & $-$0.00 & $-$0.00 & 1.08 \\
\bottomrule
\end{tabular}
\normalsize\caption{Full Lake Hongze leaderboard, ranked and columned exactly as Table~\ref{tab:full_tai} (reference RMSE $0.871$, reference Brier $0.269$, median station spacing $11.2$\,km).}
\label{tab:full_hongze}
\end{table*}

\begin{table*}[t]
\centering\small
\setlength{\tabcolsep}{6pt}
\begin{tabular}{@{}lccc@{}}
\toprule
Model & Lake Tai & Lake Chao & Lake Hongze \\
\midrule
\texttt{perceiver} (C1)      & $-0.19$\,[$-.23,-.16$] & $+0.24$\,[$.21,.27$]  & $+0.22$\,[$.19,.26$] \\
\texttt{mmgn} (C3)           & $+0.11$\,[$.03,.14$]  & $-0.02$\,[$-.04,.02$]  & $-0.27$\,[$-.31,-.22$] \\
\texttt{ignnk} (C1)          & $+0.60$\,[$.56,.63$]  & $-0.37$\,[$-.37,-.32$] & $-0.65$\,[$-.67,-.63$] \\
\texttt{ggnet} (C3)          & $-0.36$\,[$-.41,-.33$] & $+0.13$\,[$.09,.17$]  & $-0.55$\,[$-.58,-.51$] \\
\texttt{vnnet} (C3)          & $+0.43$\,[$.38,.46$]  & $-0.17$\,[$-.18,-.13$] & $-0.41$\,[$-.43,-.38$] \\
\texttt{ignnk}$_{\text{sat}}$ (C3) & $+0.54$\,[$.49,.56$]  & $-0.31$\,[$-.35,-.28$] & $-0.50$\,[$-.53,-.47$] \\
\bottomrule
\end{tabular}
\normalsize\caption{Station-contrast $r_\text{struct}$ in log space after subtracting the station
climatology. Brackets give archived resampling percentiles for descriptive comparison
(Appendix~\ref{app:metrics}). \texttt{ignnk}$_{\text{sat}}$ is IGNNK at C3. The empirical per-lake
references are $+0.24$, $-0.50$ and $-0.51$ (Table~\ref{tab:nulls}).}
\label{tab:rstruct_ci}
\end{table*}

\section{Match-up Robustness}
\label{app:matchup}

The finding that the operational satellite \chl{} product does not track absolute in-situ
concentration (Section~\ref{sec:benchmark}) could in principle be an artifact of a loose match-up.
We recompute the station-satellite correlation under a Bailey and Werdell style protocol
\citep{bailey2006}: for each in-situ observation we take the satellite value from an $N\times N$
window centred on the station pixel, optionally apply a coefficient-of-variation homogeneity filter
(``cv''), and for Sentinel-3 optionally drop pixels flagged by the retrieval quality mask (``qc''). We then
correlate the window value against the in-situ reading in raw, $\log1p$, and rank space.
Table~\ref{tab:matchup_all} gives the \emph{full} grid
(\texttt{outputs/matchup\_bw.csv}): $1\times1$, $3\times3$, $5\times5$, with and without the CV
filter, and for Sentinel-3 both quality states, across all three lakes and both sensors.

\begin{table*}[t]
\centering\small
\setlength{\tabcolsep}{6pt}
\begin{tabular}{@{}lllcrrrr@{}}
\toprule
Lake & Sensor & Window & QC & $n$ & $r_\text{raw}$ & $r_{\log}$ & $\rho$ \\
\midrule
Lake Tai  & GOCI & $1\times1$        & --   & 824  & $0.016$  & $0.109$  & $0.123$ \\
       & GOCI & $3\times3$        & --   & 855  & $0.021$  & $0.109$  & $0.112$ \\
       & GOCI & $3\times3$\,cv    & --   & 811  & $0.056$  & $0.146$  & $0.135$ \\
       & GOCI & $5\times5$        & --   & 864  & $0.003$  & $0.070$  & $0.087$ \\
       & GOCI & $5\times5$\,cv    & --   & 788  & $0.061$  & $0.169$  & $0.159$ \\
\addlinespace
       & Sentinel-3 & $1\times1$        & noqc & 3530 & $-0.012$ & $0.008$  & $0.024$ \\
       & Sentinel-3 & $1\times1$        & qc   & 2787 & $-0.011$ & $-0.020$ & $0.004$ \\
       & Sentinel-3 & $3\times3$        & noqc & 3651 & $-0.029$ & $0.049$  & $0.070$ \\
       & Sentinel-3 & $3\times3$        & qc   & 2844 & $-0.032$ & $0.019$  & $0.047$ \\
       & Sentinel-3 & $3\times3$\,cv    & noqc & 2693 & $-0.004$ & $0.100$  & $0.096$ \\
       & Sentinel-3 & $3\times3$\,cv    & qc   & 2066 & $0.007$  & $0.101$  & $0.106$ \\
       & Sentinel-3 & $5\times5$        & noqc & 3566 & $-0.012$ & $0.080$  & $0.096$ \\
       & Sentinel-3 & $5\times5$        & qc   & 2764 & $-0.015$ & $0.047$  & $0.070$ \\
       & Sentinel-3 & $5\times5$\,cv    & noqc & 2331 & $0.007$  & $0.112$  & $0.094$ \\
       & Sentinel-3 & $5\times5$\,cv    & qc   & 1780 & $0.007$  & $0.102$  & $0.100$ \\
\midrule
Lake Chao & GOCI & $1\times1$        & --   & 1820 & $-0.007$ & $0.019$  & $0.056$ \\
       & GOCI & $3\times3$        & --   & 1798 & $-0.012$ & $0.015$  & $0.052$ \\
       & GOCI & $3\times3$\,cv    & --   & 1740 & $-0.012$ & $0.010$  & $0.049$ \\
       & GOCI & $5\times5$        & --   & 1779 & $-0.012$ & $0.010$  & $0.050$ \\
       & GOCI & $5\times5$\,cv    & --   & 1687 & $-0.004$ & $0.022$  & $0.058$ \\
\addlinespace
       & Sentinel-3 & $1\times1$        & noqc & 4866 & $-0.039$ & $-0.074$ & $-0.106$ \\
       & Sentinel-3 & $1\times1$        & qc   & 3665 & $-0.035$ & $-0.078$ & $-0.114$ \\
       & Sentinel-3 & $3\times3$        & noqc & 5353 & $-0.020$ & $-0.059$ & $-0.090$ \\
       & Sentinel-3 & $3\times3$        & qc   & 4048 & $-0.010$ & $-0.058$ & $-0.094$ \\
       & Sentinel-3 & $3\times3$\,cv    & noqc & 4922 & $-0.014$ & $-0.054$ & $-0.085$ \\
       & Sentinel-3 & $3\times3$\,cv    & qc   & 3703 & $-0.002$ & $-0.054$ & $-0.090$ \\
       & Sentinel-3 & $5\times5$        & noqc & 5249 & $-0.030$ & $-0.064$ & $-0.097$ \\
       & Sentinel-3 & $5\times5$        & qc   & 3949 & $-0.023$ & $-0.068$ & $-0.106$ \\
       & Sentinel-3 & $5\times5$\,cv    & noqc & 4508 & $-0.033$ & $-0.068$ & $-0.100$ \\
       & Sentinel-3 & $5\times5$\,cv    & qc   & 3378 & $-0.030$ & $-0.077$ & $-0.115$ \\
\midrule
Lake Hongze & GOCI & $1\times1$        & --   & 1434 & $-0.083$ & $-0.071$ & $-0.122$ \\
       & GOCI & $3\times3$        & --   & 1424 & $-0.104$ & $-0.107$ & $-0.145$ \\
       & GOCI & $3\times3$\,cv    & --   & 1393 & $-0.114$ & $-0.112$ & $-0.151$ \\
       & GOCI & $5\times5$        & --   & 1420 & $-0.116$ & $-0.130$ & $-0.160$ \\
       & GOCI & $5\times5$\,cv    & --   & 1361 & $-0.134$ & $-0.135$ & $-0.166$ \\
\addlinespace
       & Sentinel-3 & $1\times1$        & noqc & 3587 & $0.138$  & $0.142$  & $0.149$ \\
       & Sentinel-3 & $1\times1$        & qc   & 2581 & $0.082$  & $0.070$  & $0.084$ \\
       & Sentinel-3 & $3\times3$        & noqc & 3936 & $0.134$  & $0.155$  & $0.165$ \\
       & Sentinel-3 & $3\times3$        & qc   & 2782 & $0.107$  & $0.090$  & $0.102$ \\
       & Sentinel-3 & $3\times3$\,cv    & noqc & 3741 & $0.145$  & $0.162$  & $0.174$ \\
       & Sentinel-3 & $3\times3$\,cv    & qc   & 2653 & $0.133$  & $0.107$  & $0.115$ \\
       & Sentinel-3 & $5\times5$        & noqc & 3943 & $0.141$  & $0.160$  & $0.168$ \\
       & Sentinel-3 & $5\times5$        & qc   & 2784 & $0.107$  & $0.087$  & $0.098$ \\
       & Sentinel-3 & $5\times5$\,cv    & noqc & 3536 & $0.150$  & $0.161$  & $0.169$ \\
       & Sentinel-3 & $5\times5$\,cv    & qc   & 2522 & $0.131$  & $0.099$  & $0.103$ \\
\bottomrule
\end{tabular}
\normalsize\caption{Per-lake match-up grid across all three lakes and both sensors (\texttt{outputs/matchup\_bw.csv}). $r_\text{raw}$/$r_{\log}$ are Pearson on raw/$\log1p$. $\rho$ is Spearman rank. ``cv'' adds the CV homogeneity filter. ``qc'' applies the Sentinel-3 quality mask. GOCI uses its native validity mask without an additional QC variant. Counts are distinct station-time observations in this diagnostic.}
\label{tab:matchup_all}
\end{table*}

Across all three lakes, both sensors, and every window/filter combination, no coefficient (Pearson,
log-Pearson, or Spearman) reaches $0.18$ in magnitude (the largest is $\rho=0.174$, Sentinel-3 on Lake
Hongze at $3\times3$\,cv). Tightening the match-up does not reveal a hidden agreement, and on the one
sensor-lake that looks least null, Sentinel-3 on Lake Hongze, the stricter quality filtering (qc)
\emph{lowers} the correlation rather than raising it. Varying spatial windows and quality filters yielded weak correlations in this diagnostic.

\paragraph{A red-edge index on Lake Tai.}
We computed a Maximum Chlorophyll Index from GOCI-II remote-sensing reflectance $R_{rs}$
at $680$, $709$ and $745$\,nm \citep{gower2005}. The four-year analysis used
\begin{equation}
\mathrm{MCI} = R_{709} - R_{680} - \left(R_{745}-R_{680}\right)\,\frac{29}{65}.
\end{equation}
The older 2024 diagnostic used coefficient $28/72$ and gave Spearman $0.385$ and log-Pearson
$0.314$ on $704$ valid MCI records. On $699$ jointly valid 2024 records, Spearman correlations
were $0.378$ for that index and $-0.105$ for operational \chl{}. The four-year comparison
on $2629$ jointly valid records gave $0.395$ versus $0.089$.

The separate C2 experiment replaced the original GOCI channel with MCI across $10{,}754$
Tai scenes. On the same $6399$ held-out rows, Value increased by $0.032/0.009$ and
station-contrast correlation by $0.041/0.045$ for IGNNK/MMGN. IGNNK's Brier skill also increased
by $0.054$. On $150$ common scenes,
both $S_\text{both}$ change intervals included zero. Thus the station metrics improved on
this input comparison, while the dual-satellite proxy gain was unresolved.

\begin{figure*}[!t]
\centering
\includegraphics[width=\textwidth]{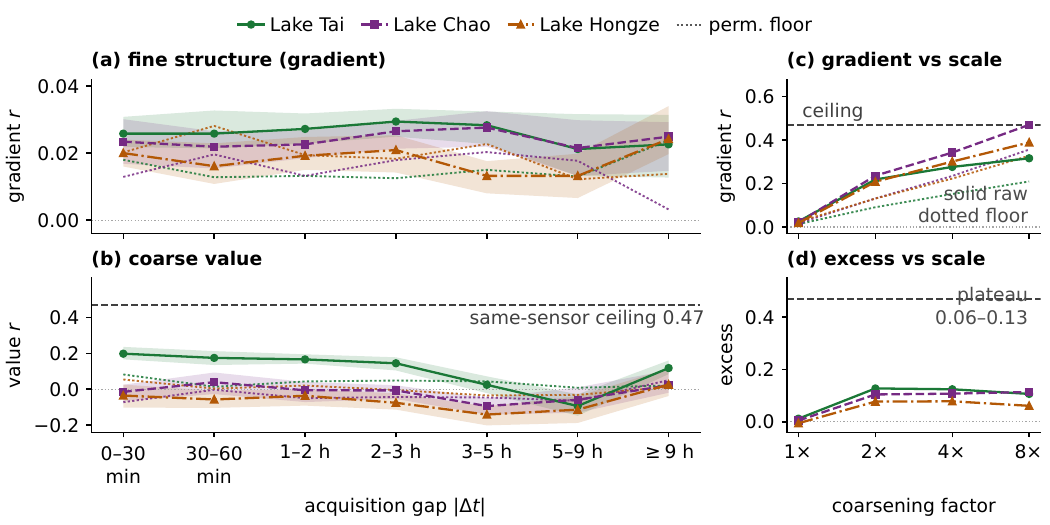}
\caption{Cross-sensor gradient agreement by acquisition separation. Binning is by the \emph{true} GOCI--Sentinel-3 acquisition gap. (a)~Fine-structure gradient agreement is flat at $r\approx0.02$--$0.03$ including at $0$--$30$\,min, sitting on its own permutation floor (dotted). (b)~Coarse-field value agreement decays with the gap only on Lake Tai, staying far under the same-sensor reference (dashed). (c,d)~Coarsening raises raw agreement but the floor rises with it, so the excess plateaus below the ceiling. Bands are $95\%$ scene bootstrap.}
\label{fig:timelag}
\end{figure*}

The cross-sensor timing check groups GOCI--Sentinel-3 pairs by actual acquisition separation.
Weak gradient agreement persists in the available short-separation pairs
(Figure~\ref{fig:timelag}).

\section{Leakage: Temporal vs Random Splits}
\label{app:leakage}

The benchmark assigns splits by GOCI scene date (train $\le$2023, validation 2024\,H1, test 2024\,H2)
rather than random $k$-fold. Station \chl{} is strongly autocorrelated in both time and space, so a
random fold places observations from the same scene, and from adjacent times at the same station, on
both sides of the split. A model can then reach a held-out station by interpolating near-identical
neighbours it has effectively already seen. In our data a random fold substantially inflates held-out station-value skill relative to the temporal split, which measures leakage rather than reconstruction skill. Reporting it would overstate what any method achieves and hide the difficulty the benchmark
exposes. We therefore use temporal splits throughout, and we filter only the \emph{training} set on
satellite validity, never validation or test, so all methods are scored on the same held-out cells.

\section{Offline Station Operating Points}
\label{app:operating}

The deliverable comprises a whole-lake field $\mu$, a heuristic uncertainty scale $\sigma$, and a
bloom-risk map $P(\chl\ge\theta)$ (Section~\ref{sec:discussion}, Figure~\ref{fig:deliverable}).
The station alarm and station intervals below are offline evaluations. Their conformal guarantees
are conditional on the corresponding sampling assumptions. Neither assessment establishes
between-station coverage or accuracy.

\paragraph{Choosing the map illustration.}
The maps show MMGN-C3, selected for its positive dual-satellite point estimates on Tai, Chao
and Hongze ($0.09$, $0.04$, $0.11$) and the appearance of the selected fields. The Chao interval
includes zero (Table~\ref{tab:both_ci}). IGNNK has stronger proxy agreement on Chao and Hongze;
its virtual-node readout produces radial patterns around the gauges in the examples. Example
U-Net fields show striping. Neither this visual comparison nor proxy agreement validates
between-station \chl{} accuracy. Hongze MMGN has station Value $-0.084$ and
$r_\text{struct}=-0.27$.

The map uses $\sigma(x)=s[1+0.8v(x)]$, where $v(x)$ is the kriging variance normalised to
$[0,1]$ and $s$ is a fixed lake-specific scale. It visualises
$\Phi((\log(\max(\mu(x),0.3))-\log(12))/\sigma(x))$ with concentrations in mg\,m$^{-3}$.
This map calculation is separate from the station alert rule below.

\begin{figure*}[!t]
\centering
\includegraphics[width=\textwidth]{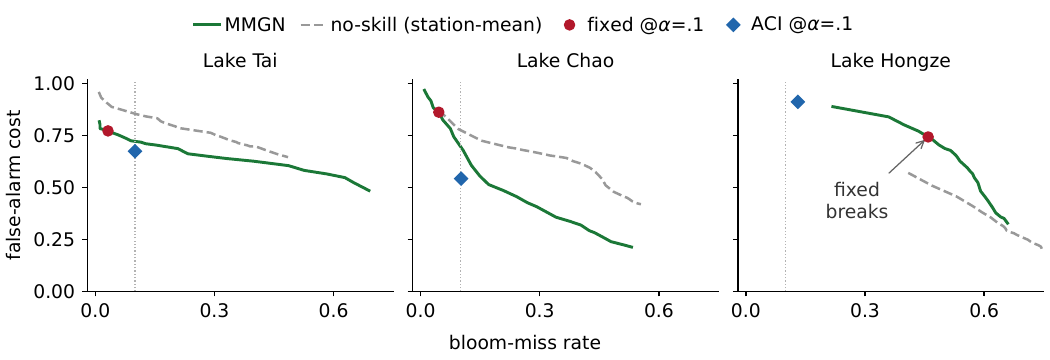}
\caption{The risk-controlled decision and its limit. False-alarm cost vs bloom-miss rate as the nominal conformal level is swept, per lake. The \texttt{mmgn} point (green) lies below the no-skill station-mean alarm on Tai and Chao. Marked points show the observed rates under the temporal split at a nominal $\alpha{=}0.1$. The adaptive rule (blue) reduces misses on Hongze relative to the fixed rule (red), with a high false-alarm rate.}
\label{fig:operating}
\end{figure*}

\paragraph{G1: station alert threshold.}
The safety-critical quantity is the miss rate, declaring no bloom where $\chl\ge\theta$. We alert when the
field score $s=\mu$ at a location clears a threshold $\lambda$, and calibrate $\lambda$ by conformal risk
control \citep{bates2021,angelopoulos2024}. At nominal level $\alpha$, the archived implementation
uses the $\lceil(n+1)\alpha\rceil$-th smallest calibration \emph{bloom} score, with rank clipped to
$[1,n]$. Under exchangeability with no ties the miss probability is the selected rank divided by
$n+1$. The time split alone does not establish exchangeability or conditional coverage
\citep{barber2021}. The Lake Hongze result below shows the limits of
calibration over time. An uncalibrated readout ($\mu\ge\theta$) misses $96/48/66\%$ of held-out blooms
on the three lakes. On Tai and Chao, at matched miss rates the calibrated alarm's false-alarm cost
is below that of a no-skill leave-one-out station-mean alarm run through the identical machinery
(Figure~\ref{fig:operating}).

\begin{figure*}[t]
\centering
\includegraphics[width=\textwidth]{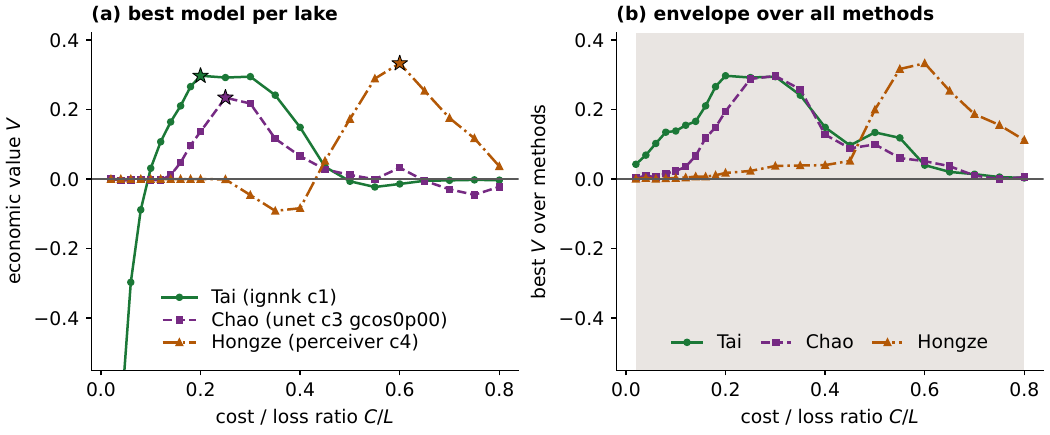}
\caption{Relative economic value over the cost-loss ratio, referenced to the better trivial policy ($V>0$ outperforms always/never-alert). (a)~Best value-skill model per lake (peak starred). (b)~The envelope over all methods. The envelope is positive across nearly the whole range, but no single model attains it, and the selected reconstruction (\texttt{mmgn}, C3) is positive only on the narrower cost-ratio bands given below.}
\label{fig:value}
\end{figure*}

We do not fix the cost of a false alarm relative to a miss, because that ratio is an operational
quantity we are not positioned to set. Instead we sweep it and report relative economic value against
the better of the two trivial policies, always alert or never alert \citep{murphy1977,richardson2000}.
For the deliverable base, value is positive but over a \emph{restricted} band of cost ratios and at a
modest level: $V$ peaks at $0.086$, $0.078$ and $0.069$, and exceeds zero only on
$C/L\in[0.02,0.14]$, $[0.02,0.30]$ and $[0.08,0.65]$ (Figure~\ref{fig:value}). Outside those bands the
operator would do at least as well alerting always or never. We state this rather than the benchmark
envelope, which is markedly wider and higher ($V$ up to $0.297$, $0.296$ and $0.333$ across the whole
swept range) but belongs to other models (\texttt{ignnk} at C1, \texttt{perceiver} at C1, and
\texttt{perceiver} at C4), none of which we would deploy, for the base-selection reasons above.
The gap between the envelope and the base is the cost of choosing a base on
the map-selection criteria. On Lake Tai the selected base has positive relative economic value
over a narrow range of costs.

\paragraph{G2: station-level anchoring.}
We wrap every model, point or generative, with a split-conformal interval on the absolute station residual
\citep{vovk2005,angelopoulos2023}: the radius is the $\lceil(n{+}1)(1-\alpha)\rceil$ order statistic of the
calibration residuals. The nominal marginal station coverage relies on exchangeability of station
residuals. The resulting intervals describe station anchoring. Proxy agreement is a separate
evaluation diagnostic for the ungauged interior.

\paragraph{Temporal replay and its limit.}
The original Figure~\ref{fig:operating} uses seed 1 and a temporal split of the archived test
predictions. At a nominal $10\%$ miss target, fixed MMGN-C3 misses $3.2/4.6/45.9\%$ of
observed blooms, with $77.3/86.3/74.4\%$ false alarms (Tai/Chao/Hongze). The
Hongze adaptive replay \citep{gibbs2021} reduces misses to about $13\%$ at about $91\%$ false alarms.
The replay does not isolate the cause of the higher Hongze miss rate.

The separately archived P3 station replay uses three-seed MMGN-C3 predictions. It uses
the original Tai model and separate archived Chao and Hongze runs. The earlier test block
sets the threshold and the later block evaluates it. Fixed-alert miss rates are
$3.5/2.7/43.1\%$ and false-alarm rates $76.6/84.7/79.1\%$.
Same-day Sentinel-3 input can postdate the nominal GOCI scene, so this is a chronological
decision-stage evaluation on archived reconstructions. The time split alone does not
establish exchangeability or prospective performance.

\section{Extended Results}
\label{app:extended}

This appendix collects the structure-axis controls behind Section~\ref{sec:exp}: same-sensor
repeatability and cross-sensor comparisons by registration and acquisition separation.

\paragraph{Same-sensor repeatability.}\label{par:ceiling}
We compare same-day GOCI acquisitions using Sobel-gradient correlation above the
mismatched-date permutation floor. At one to two hours, the excess is $+0.275$,
$+0.330$ and $+0.257$ on Tai, Chao and Hongze. Pooling all separations gives
$+0.210$, $+0.212$ and $+0.194$ ($374$--$583$ scene pairs per lake). The lower values
when pooling gaps are consistent with evolving water patterns, time-varying retrieval
effects, or both. These results establish repeatability in the retrievals. They do not
set a mathematical upper bound for model agreement or establish interior \chl{} accuracy.

Shifting one GOCI field by one pixel reduces agreement by $15$--$17\%$; shifting by
two pixels reduces it by $28$--$33\%$. Agreement remains higher than in the measured
cross-sensor short-gap comparisons. The control probes sensitivity to small offsets.

\paragraph{What the second sensor can verify.}
Table~\ref{tab:structure} gives the C3 proxy profiles. Relative to the floors in
Table~\ref{tab:nulls}, using Sentinel-3 can improve agreement with that input. A simple
mean of the two scene-normalised products on jointly valid pixels also yields
$S_\text{both}=0.331/0.226/0.092$ (Tai/Chao/Hongze), on $36/36/46$ scenes under the
original scoring masks. These supports differ from those of the learned models. The
mean illustrates how direct proxy mixing can yield positive agreement.

\begin{table*}[t]
\centering\small
\begin{tabular}{@{}llcccccc@{}}
\toprule
& & \multicolumn{2}{c}{Lake Tai} & \multicolumn{2}{c}{Lake Chao} & \multicolumn{2}{c}{Lake Hongze}\\
\cmidrule(lr){3-4}\cmidrule(lr){5-6}\cmidrule(lr){7-8}
Model & Structure profile & GOCI & Sentinel-3 & GOCI & Sentinel-3 & GOCI & Sentinel-3\\
\midrule
\texttt{unet} (C3, $\lambda{=}0.5$) & single-reference (GOCI) & \textbf{0.72} & 0.00 & \textbf{0.91} & $-0.18$ & \textbf{0.83} & $-0.03$\\
\texttt{fno} (C3, $\lambda{=}0.5$)  & single-reference (GOCI) & 0.70 & 0.01 & 0.83 & $-0.00$ & 0.71 & 0.11\\
\texttt{ignnk} (C3)             & two-sensor                & 0.33 & 0.05 & 0.39 & \textbf{0.23} & 0.37 & \textbf{0.29}\\
\texttt{mmgn} (C3)              & two-sensor (weak)         & 0.33 & \textbf{0.09} & 0.29 & 0.04 & 0.27 & 0.11\\
\texttt{vnnet} (C3)             & at chance                 & 0.08 & 0.03 & $-0.04$ & 0.00 & 0.04 & 0.02\\
\texttt{perceiver} (C3)         & at chance                 & 0.00 & $-0.03$ & 0.01 & $-0.01$ & $-0.01$ & $-0.00$\\
\bottomrule
\end{tabular}
\normalsize\caption{Dense structure at C3 as excess over each sensor's own permutation floor
(three-seed mean), with bold marking each column's strongest agreement. The ranked corroborated axis
is the smaller entry of each lake's pair. The GOCI-supervised configurations can lead
the GOCI column while being limited by Sentinel-3 agreement. The per-sensor floor measures
agreement under a date permutation. \texttt{imputeformer} emits no field and is
omitted.}
\label{tab:structure}
\end{table*}

At sub-30-minute acquisition separation, cross-sensor gradient correlations are
$0.026$, $0.023$ and $0.020$ on $296$, $187$ and $224$ scenes, against floors of
$0.018$, $0.013$ and $0.020$. The short-gap comparisons retain small excess agreement
in the available scenes.

\section{Reproducibility}
\label{app:repro}

\paragraph{Environment.}
Python 3.12 with PyTorch 2.12.1 (CUDA 12.6) and \texttt{torch\_geometric}. Official model code is
vendored under \texttt{models/*\_official/} unchanged, and library baselines are pinned
(\texttt{neuraloperator==2.0.0} for FNO; DAPPER v1.8.1 for the EnKF; PyKrige, scikit-learn,
segmentation-models-pytorch, diffusers). Runs are lake-agnostic through environment variables
(\texttt{SCENE\_DATA\_ROOT}, \texttt{SCENE\_META}, \texttt{SCENE\_OUT}) and the \texttt{LakeConfig}
registry (\texttt{dataset/lakes.py}), which fixes each lake's grid, split table, and satellite
caches.

\paragraph{Determinism and seeds.}
The leaderboards give the seed count for each stochastic run. Station scores use paired
seed-mean predictions. Dense proxy scores use seed-wise scene medians. The station residual
scale uses blocks split at the median test-scene date. Scene-bootstrap draws use a fixed seed.
Fixed operating point: $\theta=12$, $\alpha=0.1$, physical clip $[0,229]$\,mg\,m$^{-3}$.

\paragraph{Script $\to$ output index.}
\begin{table*}[t]
\centering\small
\setlength{\tabcolsep}{6pt}
\begin{tabular}{@{}p{6.2cm}p{5.4cm}p{5.0cm}@{}}
\toprule
Analysis & Script & Output \\
\midrule
Split / alignment build & \texttt{build\_lake\_alignment.py} & \texttt{split\_index.csv} \\
Model training \& preds & \texttt{run.py} $\to$ per-model \texttt{run\_*.py} & \texttt{preds\_*.csv}, \texttt{fields/*.npz} \\
Four ranking axes, value curve, and $\sigma$ calibration & \texttt{eval\_protocol\_v2.py} & \texttt{eval\_protocol\_v2.csv} \\
Dense structure ($r_\text{grad}$ vs GOCI/Sentinel-3) & \texttt{RECOMPUTE\_rgrad.py} & \texttt{RECOMPUTE\_rgrad.csv} \\
Match-up robustness & \texttt{matchup\_bw.py} & \texttt{matchup\_bw.csv} \\
GOCI / Sentinel-3 caches & \texttt{cache\_goci.py}, \texttt{cache\_olci.py} & \texttt{goci\_cache.npy}, \texttt{olci\_cache.npy} \\
\bottomrule
\end{tabular}
\normalsize\caption{Script-to-output index for the benchmark. Training and evaluation use the archived
\texttt{split\_index.csv} files.}
\label{tab:repro}
\end{table*}

\paragraph{Scope of the archived runs.}
Tables~\ref{tab:full_tai}--\ref{tab:full_hongze} report the model-specific configurations and
available seed counts, including the smaller budgets for some generative methods.

\section{Confidence Intervals for the Corroborated-Structure Axis}
\label{app:both_ci}

Table~\ref{tab:both_ci} adds $95\%$ scene-block bootstrap intervals to the \emph{Both} point estimates in the \emph{Both} column of the per-lake leaderboards (Tables~\ref{tab:full_tai}--\ref{tab:full_hongze}). The minimum over the two satellites is taken \emph{inside} each replicate on the same resampled scenes, and the permutation floor of each sensor is held fixed. The intervals clear zero for \texttt{ignnk} on all three lakes and for \texttt{mmgn} on Tai and Hongze. Other positive intervals include FNO on Hongze, flow matching on Chao, and U-Net with $\lambda=0$ on Tai. Interval signs use unrounded endpoints.

\begin{table*}[t]
\centering\small
\begin{tabular}{@{}lccc@{}}
\toprule
\emph{Both} at C3 & Lake Tai & Lake Chao & Lake Hongze \\
\midrule
\texttt{ignnk} & 0.05\,[0.03,0.08] & 0.23\,[0.20,0.27] & 0.29\,[0.27,0.33] \\
\texttt{mmgn} & 0.09\,[0.05,0.14] & 0.04\,[$-$0.01,0.08] & 0.11\,[0.08,0.13] \\
\texttt{fno} & 0.01\,[$-$0.00,0.02] & $-$0.00\,[$-$0.04,0.15] & 0.11\,[0.08,0.13] \\
\texttt{fm} & 0.01\,[0.00,0.03] & 0.05\,[0.03,0.07] & 0.00\,[$-$0.00,0.01] \\
\texttt{unet}$^{\ast}$ & 0.03\,[0.02,0.05] & $-$0.01\,[$-$0.06,$-$0.00] & 0.01\,[$-$0.01,0.02] \\
\texttt{fno}$^{\ast}$ & 0.00\,[0.00,0.00] & 0.01\,[$-$0.02,0.02] & 0.01\,[0.00,0.02] \\
\texttt{vnnet} & 0.03\,[$-$0.00,0.06] & $-$0.04\,[$-$0.05,$-$0.02] & 0.02\,[0.00,0.03] \\
\texttt{sda} & 0.00\,[$-$0.01,0.01] & $-$0.00\,[$-$0.03,0.01] & 0.00\,[$-$0.01,0.01] \\
\texttt{diffrecon} & 0.01\,[$-$0.02,0.02] & $-$0.01\,[$-$0.05,0.01] & $-$0.02\,[$-$0.04,0.00] \\
\texttt{ggnet} & $-$0.02\,[$-$0.05,0.00] & $-$0.02\,[$-$0.05,0.00] & $-$0.00\,[$-$0.01,0.01] \\
\texttt{perceiver} & $-$0.03\,[$-$0.04,0.00] & $-$0.01\,[$-$0.02,0.02] & $-$0.01\,[$-$0.04,0.00] \\
\texttt{unet} & 0.00\,[$-$0.02,0.04] & $-$0.18\,[$-$0.22,$-$0.13] & $-$0.03\,[$-$0.06,$-$0.00] \\
\bottomrule
\end{tabular}
\normalsize\caption{Corroborated-structure score \emph{Both} at C3 for every field model, with $95\%$ scene-block bootstrap intervals ($2000$ replicates), the companion of the \emph{Both} point estimates in Tables~\ref{tab:full_tai}--\ref{tab:full_hongze}. \emph{Both} is the minimum, over the two satellites, of Sobel-gradient agreement net of each sensor's permutation floor, with the minimum taken inside each replicate. $^{\ast}$ marks the $\lambda{=}0$ gradient-structure-loss ablation. Rows are ordered by mean \emph{Both}.}
\label{tab:both_ci}
\end{table*}

\section{Possible Contributors to Retrieval Disagreement}
\label{app:retrievals}

Suspended sediment and coloured dissolved organic matter can confound chlorophyll retrievals
in turbid waters \citep{acixaqua2021,giardino2025acix}. Median turbidity is about $38$, $57$
and $50$\,NTU on Tai, Chao and Hongze. The three-lake comparison cannot identify the source
of the disagreement in Figure~\ref{fig:corr}. The Tai red-edge diagnostic shows that a different
input can track station observations more closely (Appendix~\ref{app:matchup}). The proxy
metric measures agreement with the retrievals used here.

\section{Broader Impact and Equity}
\label{app:impact}

BloomField provides retrospective evidence for field reconstruction and station-level
alert evaluation. The risk map can help prioritise follow-up sampling alongside station
monitoring. Between-station errors and uncertainty coverage remain unverified.
On Hongze, with six stations, the fixed offline alert missed about $46\%$ of blooms.
Adaptive replay reduced misses to about $13\%$ with about $91\%$ false alarms
(Appendix~\ref{app:operating}). The observed trade-off highlights the monitoring burden
when using the maps in less densely observed waters. Prospective use requires evaluation
with the local data availability, station coverage and relative costs of misses and false alarms.

\end{document}